\documentclass[conference]{IEEEtran}
\IEEEoverridecommandlockouts
\usepackage{cite}
\usepackage{amsmath,amssymb,amsfonts}
\usepackage{algorithm}
\usepackage{algpseudocode}
\usepackage{booktabs}
\usepackage{multirow}
\usepackage{array}
\usepackage{url}
\usepackage{microtype}
\usepackage{graphicx}
\usepackage{textcomp}
\usepackage{xcolor}
\def\BibTeX{{\rm B\kern-.05em{\sc i\kern-.025em b}\kern-.08em
    T\kern-.1667em\lower.7ex\hbox{E}\kern-.125emX}}

\usepackage{amsmath,amsfonts,bm}

\def\eqref#1{equation~\ref{#1}}

\def\1{\bm{1}}

\DeclareMathAlphabet{\mathsfit}{\encodingdefault}{\sfdefault}{m}{sl}
\SetMathAlphabet{\mathsfit}{bold}{\encodingdefault}{\sfdefault}{bx}{n}

\providecommand{\citep}{\cite}
\providecommand{\citet}{\cite}

\newcommand{\fitbox}[1]{\resizebox{\ifdim\width>\linewidth\linewidth\else\width\fi}{!}{#1}}

\colorlet{impup}{green!50!black}
\colorlet{impdn}{red!75!black}
\newcommand{\impp}[1]{\,{\scriptsize\color{impup}(+#1\%)}}
\newcommand{\impn}[1]{\,{\scriptsize\color{impdn}($-$#1\%)}}
\newcommand{\impz}{\,{\scriptsize\color{gray}(0.0\%)}}

\usepackage{orcidlink}

\begin{document}

\newcommand{\model}{\textsc{PVBoost}}

\title{\model: Posterior-Calibrated Variance Boosting for Time-Series Anomaly Detection
}

\author{\IEEEauthorblockN{Qinghua Liu
\orcidlink{0000-0003-2914-3075}}
\IEEEauthorblockA{\textit{Department of Computer Science and Engineering} \\
\textit{The Ohio State University}\\
Columbus, USA \\
liu.11085@osu.edu}
\and
\IEEEauthorblockN{John Paparrizos
\orcidlink{0000-0002-7592-748X}}
\IEEEauthorblockA{\textit{Department of Computer Science and Engineering} \\
\textit{The Ohio State University}\\
Columbus, USA \\
paparrizos.1@osu.edu}
}

\maketitle

\begin{abstract}
Time-series anomaly detection (TSAD) is typically performed without supervision in two steps: \emph{scoring}, which assigns each time step an anomaly score, and \emph{thresholding}, which converts the scores into binary decisions. Prior work largely focuses on scoring and leaves thresholding to ad hoc heuristics, yet no threshold can recover an anomaly that the scores rank below normal fluctuations. This raises a key question: \textit{given anomaly scores from a black-box detector, how can we jointly refine the scores and select a decision threshold without labels?} 
To address this question, we propose \model,  an unsupervised, model-agnostic framework that couples score refinement, i.e., correcting the scores of a fixed detector, with threshold selection. \model\ formulates refinement as iterative boosting and uses the variance of weak-learner predictions across iterations as a label-free indicator of abnormality, since anomalies are intrinsically harder to model.
Because noise also produces such variance, \model\ weights it by each time step's \emph{anomaly posterior}, the probability of belonging to the anomalous component of a Gaussian mixture fitted to the current scores. Refined scores in turn sharpen the posteriors, forming a posterior--variance feedback loop, and the final posteriors, checked by a test of whether flagged time steps form contiguous segments, determine the threshold. 
We perform an extensive evaluation using 16 statistical and neural detectors on an established TSAD benchmark comprising 530 time series across nine domains. Score refinement improves average threshold-independent VUS-PR by 6.9\% and 15.6\% over the original scores in the univariate and multivariate settings, respectively. Coupling refinement with threshold selection yields larger relative gains in average threshold-dependent F-score of 71.9\% and 132.1\%, respectively, over three-sigma thresholding of the original scores.
These findings support coupled refinement and thresholding as a practical approach to more accurate unsupervised TSAD. To foster future research, we make the implementation available.
\end{abstract}


\section{Introduction}
\label{sec:intro}

Time-series anomaly detection (TSAD) aims to identify time steps that deviate markedly from the normal behavior of a sequence and underpins applications such as system monitoring, fraud detection, and industrial diagnostics~\citep{blazquez2021review,boniol2024dive,zamanzadeh2024deep,paparrizos2025advances}. Because labeled anomalies are scarce and costly to annotate, TSAD is usually conducted in an unsupervised fashion and contains two stages: \emph{scoring}, which quantifies how abnormal each time step is, and \emph{thresholding}, which maps the continuous scores to binary labels.
\begin{figure}[!t]
  \centering
  \includegraphics[width=\linewidth]{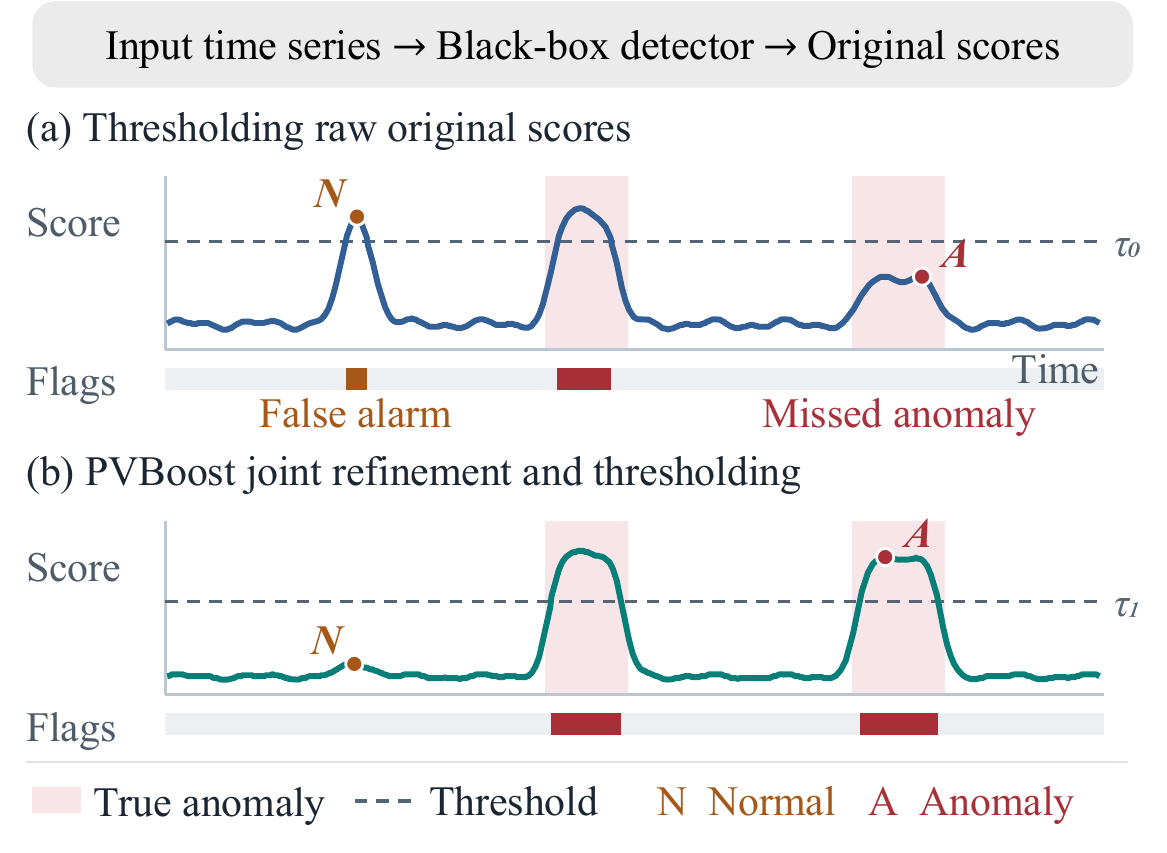}
  \vspace{-0.7cm}
  \caption{(a) Heuristic thresholding of the original scores versus (b) our \model\ score refinement followed by threshold selection.}
  \vspace{-0.4cm}
  \label{fig:pipeline}
\end{figure}
The reliability of the final detections is therefore governed jointly by the quality of the scores and by the threshold used to interpret them.

Despite extensive research on TSAD, producing reliable anomaly scores remains difficult. Unsupervised detectors encode specific assumptions about what constitutes an anomaly, such as deviation from local neighborhoods~\citep{breunig2000lof,ramaswamy2000efficient}, low likelihood under a learned distribution~\citep{scholkopf_support_1999,aggarwal_outlier_2017}, or a large discrepancy between observed and reconstructed signals~\citep{sakurada2014anomaly,tuli2022tranad}. Such assumptions rarely hold uniformly across series with heterogeneous temporal dynamics, noise characteristics, and anomaly types, and benchmark studies consistently report that no single detector dominates~\citep{schmidl2022anomaly,liu2024elephant,qiu2025tab}. Consequently, the scores of any given detector may overemphasize benign fluctuations while underweighting genuine anomalies.

Thresholding, the \emph{last mile} from anomaly scores to actionable decisions, has attracted comparatively little attention. A common practice is to use labels, either to pick the threshold that maximizes the F-score or to fix the anomaly ratio~\citep{han2022adbench,liu2024elephant}. Neither is possible in unsupervised deployment, where practitioners instead resort to statistical rules or tail models whose assumptions and parameters often fail to transfer across datasets~\citep{barnett1994outliers,siffer2017anomaly}. More fundamentally, threshold selection cannot correct an erroneous score ordering. In Fig.~\ref{fig:pipeline}(a), a normal fluctuation is scored above a true anomaly, so no threshold on these fixed scores can reject the former while detecting the latter. Remedying such errors requires modifying the scores themselves, a task we term \emph{score refinement}: learning, on top of a fixed detector and from its outputs and the input time series alone, corrected scores that rank anomalous time steps above normal ones, without retraining the detector or inspecting its internals. As Fig.~\ref{fig:pipeline}(b) illustrates, refinement followed by threshold selection recovers the anomaly that thresholding alone misses.

These observations motivate the following problem: \emph{for a black-box detector applied to a time series, can its scores be improved and converted into decisions within a single, label-free procedure?} Three challenges arise. (\textbf{C1}) \emph{Score-distribution mismatch:} scores differ in scale, shape, and tail behavior across detectors and datasets, so refinement signals and decision rules defined on raw scores do not transfer. (\textbf{C2}) \emph{Chicken-and-egg coupling:} refinement benefits from knowing which time steps are likely anomalous, whereas threshold selection depends on the quality of the refined scores. (\textbf{C3}) \emph{Double-edged uncertainty:} without labels, refinement must rely on indirect evidence. A representative source of such evidence is \emph{variance-based boosting}~\citep{ye2023uadb}, in which a sequence of weak learners is fitted to the detector's scores and time steps whose predictions fluctuate most across boosting rounds are promoted, on the premise that anomalous patterns are difficult to fit~\citep{tifrea2022semi,ye2023uadb}. Benign noise on normal time steps, however, produces large fluctuations as well, so exploiting this variance indiscriminately risks amplifying false alarms.

To address these challenges, we propose \model, an unsupervised, model-agnostic framework that integrates a probabilistic model of the scores into variance-based boosting, using only the input time series and the detector's scalar outputs. \model's key design is the \emph{anomaly posterior}: the probability that a time step's standardized score belongs to the higher-mean component of a two-component Gaussian mixture, which makes it comparable across detectors and datasets (\textbf{C1}). In each boosting round, \model\ refits the mixture to the current scores and trains a weak learner toward a target raised by the posterior-weighted prediction variance. The posterior thus \emph{gates} the variance (\textbf{C3}), indicating \emph{where} it reflects anomalies rather than noise, while the variance indicates \emph{how far} each score should move; sharper scores in turn yield more decisive posteriors, closing a \emph{posterior--variance feedback loop}. After the final round, the posteriors also set the threshold (\textbf{C2}): their mean estimates the anomaly fraction, capped by a \emph{temporal-coherence test} that checks whether the top-ranked time steps form contiguous segments rather than scattered points. The same test decides how much refinement to retain per time series, and a single configuration serves all.

\newcommand{\cmk}{{\color{impup}$\checkmark$}}
\newcommand{\xmk}{{\color{impdn}$\times$}}
\newcommand{\nap}{{\color{gray}--}}
\newcommand{\hd}[2]{\shortstack{#1\\#2}}
\begin{table}[!t]
\centering
\footnotesize
\caption{Comparison of \model\ and the baselines. \emph{Noise robustness}: refinement does not amplify normal fluctuations; \emph{Adaptive refinement}: refinement strength is chosen per time series.}
\vspace{-0.3cm}
\label{tb:intro_compare}
\setlength{\tabcolsep}{3pt}
\resizebox{\linewidth}{!}{%
\begin{tabular}{@{}ll*{6}{c}@{}}
\toprule
Method & Source &
\hd{Score}{refinement} & \hd{Auto}{threshold} &
\hd{Rate}{estimation} & \hd{Noise}{robustness} &
\hd{Temporal}{coherence} & \hd{Adaptive}{refinement} \\
\midrule
$3\sigma$       & Wiley 1994~\citep{barnett1994outliers}
                & \xmk & \cmk & \xmk & \nap & \xmk & \nap \\
Top-$k\%$       & \textemdash
                & \xmk & \cmk & \xmk & \nap & \xmk & \nap \\
POT             & KDD 2017~\citep{siffer2017anomaly}
                & \xmk & \cmk & \xmk & \nap & \xmk & \nap \\
$\gamma$GMM     & ICML 2023~\citep{perini2023estimating}
                & \xmk & \cmk & \cmk & \nap & \xmk & \nap \\
UADB            & ICDE 2023~\citep{ye2023uadb}
                & \cmk & \xmk & \nap & \xmk & \xmk & \xmk \\
\midrule
\textbf{\model} & This work
                & \cmk & \cmk & \cmk & \cmk & \cmk & \cmk \\
\bottomrule
\end{tabular}}
\vspace{-0.4cm}
\end{table}

Table~\ref{tb:intro_compare} positions \model\ against the comparative baselines. Thresholding rules act on fixed scores and thus cannot repair an incorrect ordering; in addition, they presuppose a tail shape ($3\sigma$ rule~\citep{barnett1994outliers}, POT~\citep{siffer2017anomaly}), require the anomaly rate as input (Top-$k\%$), or may sometimes return no threshold at all ($\gamma$GMM~\citep{perini2023estimating}). UADB~\citep{ye2023uadb} refines scores via variance-based boosting but produces no threshold and treats all variance uniformly, regardless of whether it originates from anomalies or from noise. Among these methods, \model\ is the only one that refines scores and selects a threshold within one procedure, gates the variance with anomaly posteriors, and exploits temporal coherence to set both the threshold and the per-series refinement strength.

We perform extensive evaluation of \model\ on TSB-AD~\citep{liu2024elephant}, a curated benchmark of $530$ univariate and multivariate time series from nine domains, with $16$ statistical and neural detectors, including the latest time-series foundation models. On the univariate and multivariate suites, respectively, \model\ improves mean VUS-PR~\citep{boniol2025vus} over the original scores by $6.9\%$ and $15.6\%$, whereas UADB lowers it by $8.9\%$ on the univariate suite; gains concentrate on detectors with weak source scores. \model's complete procedure improves mean F-score over the widely used $3\sigma$ rule by $71.9\%$ and $132.1\%$, and outperforms both the $3\sigma$ and POT for each of the $16$ detectors on both suites. Moreover, posterior estimates indicate convergence of the refinement process, enabling \model\ to scale more effectively than UADB in practice. To support future research and facilitate reproducibility, we make our implementations publicly available~\citep{pvboost}.

We start by reviewing related works (Section~\ref{sec:related}) and then present our contributions:
\begin{itemize}
    \item \textbf{Last-mile problem framing.} We formalize the last-mile problem of jointly refining and thresholding the scores of black-box detectors (Section~\ref{ssec:formulation}).
    \item \textbf{Posterior-gated boosting.} We introduce \model, which gates the prediction variance of boosting with mixture-model anomaly posteriors, so that refinement amplifies anomalies rather than noise; refined scores in turn sharpen the posteriors, forming a self-reinforcing posterior--variance loop (Sections~\ref{ssec:overview}--\ref{ssec:boosting}).
    \item \textbf{Coherence-capped thresholding.} \model\ derives the threshold from the same posteriors, capping their anomaly-rate estimate with a temporal-coherence test; the same test sets the per-series refinement strength, with no labels or preset anomaly rate (Section~\ref{ssec:threshold}).
    \item \textbf{Broad empirical validation.} Experiments across diverse detectors and domains show improvements in scoring quality and detection F-score, and ablations confirm that each component contributes to the gains, complemented by sensitivity and runtime analyses (Section~\ref{sec:exp}).
\end{itemize}
Finally, we discuss limitations (Section~\ref{sec:limitations}) and conclude with implications of our work (Section~\ref{sec:conclusion}).

\section{Related Work}
\label{sec:related}

In this section, we first review TSAD methods (Section~\ref{ssec:tsad}), followed by automated solutions (Section~\ref{ssec:automl}), and conclude with a discussion of thresholding techniques (Section~\ref{ssec:thresholding}).

\subsection{Time-Series Anomaly Detection}
\label{ssec:tsad}



TSAD identifies unusual patterns in temporal data, with challenges arising from diverse anomaly types and manifestations. Time series are categorized as univariate or multivariate, and anomalies as point, contextual, or collective~\citep{paparrizos2025advances}.
Decades of research have produced diverse TSAD methods~\citep{schmidl2022anomaly,boniol2024dive}, broadly grouped by their underlying principles. \emph{Distance-based methods} measure subsequence deviations from reference patterns or nearest neighbors~\citep{breunig2000lof,boniol2021unsupervised}. \emph{Density-based methods} identify anomalies in low-density regions using distributional sparsity rather than pairwise distances alone~\citep{liu2008isolation,aggarwal2017introduction}. \emph{Prediction-based methods} model normal temporal dynamics and detect anomalies through reconstruction or forecasting errors~\citep{sakurada2014anomaly,munir2018deepant}. Despite their success, these methods rely on assumptions about anomaly characteristics that may not generalize across heterogeneous real-world time series and anomaly types, motivating adaptive, automated, and model-agnostic approaches.

\subsection{AutoML in Anomaly Detection}
\label{ssec:automl}


Heterogeneous anomaly patterns and time-series characteristics limit the effectiveness of any single detector across domains. Benchmark studies confirm the absence of a universal TSAD solution~\citep{liu2024elephant,qiu2025tab}, motivating growing interest in automated approaches. AutoML for TSAD comprises three paradigms~\citep{tsb_autoad,liu2025easyad}: \emph{model selection} chooses the best detector from a candidate pool~\citep{sylligardos2023choose}; \emph{ensembling} combines detectors to improve robustness~\citep{aggarwal2015theoretical,rayana2016less,schmidl2024autotsad}; and \emph{model generation} constructs new detectors using information from one or more candidate models, beyond selecting or aggregating them~\citep{cao2023autood,ye2023uadb}. Our framework follows the model-generation paradigm and is closely related to variance-based boosting methods such as UADB~\citep{ye2023uadb}, which exploit prediction discrepancies as refinement signals. Whereas prior approaches primarily rely on individual heuristics, \model\ introduces posterior calibration to give these signals a probabilistic interpretation, improving robustness and interpretability.

\subsection{Anomaly Score Thresholding}
\label{ssec:thresholding}

Evaluation protocols often set thresholds with labels, by maximizing F-score or using the ground-truth anomaly ratio~\citep{han2022adbench,liu2024elephant}, which is not possible in unsupervised deployment. Without labels, practitioners often use the \emph{three-sigma rule}~\citep{barnett1994outliers}, which sets a threshold three standard deviations above the mean but may poorly fit complex score distributions. POT~\citep{siffer2017anomaly} instead models score tails using Extreme Value Theory, while $\gamma$GMM~\citep{perini2023estimating} fits a Dirichlet-process GMM to scores from multiple detectors to infer a posterior over the contamination rate. Despite these advances, restrictive assumptions or reliance on supervision make thresholding a critical, underexplored part of unsupervised anomaly detection.
\section{Methodology}
\label{sec:methodology}

In this section, we first formalize the problem (Section~\ref{ssec:formulation}) and give an overview of \model\ (Section~\ref{ssec:overview}). We then detail the three components of its refinement loop (Sections~\ref{ssec:posterior}--\ref{ssec:boosting}), the threshold estimation that follows the loop (Section~\ref{ssec:threshold}), and implementation details (Section~\ref{ssec:implementation}).

\subsection{Problem Formulation}
\label{ssec:formulation}

\noindent \textbf{Problem setup.}
Given a time series $\mathcal{X} = \{x_1,\dots,x_n\}$, $x_i \in \mathbb{R}^d$, a source detector $f_S$ produces scores $\mathbf{s} \in \mathbb{R}^n$, with higher values indicating greater anomaly likelihood. We address the fully unsupervised \emph{last mile}: converting these scores into binary predictions $\mathbf{p} \in \{0,1\}^n$ through two coupled tasks: (i) \emph{score refinement}, which learns corrected scores on top of $f_S$, and (ii) \emph{thresholding}, which converts the refined scores into decisions. We treat $f_S$ as a black box, requiring only its scalar outputs without access to internals or gradients, which ensures compatibility with classical and deep detectors.

\noindent \textbf{Challenges.}
This setting poses the three challenges outlined in Section~\ref{sec:intro}: score distributions that differ across detectors and datasets (\textbf{C1}), the mutual dependence of refinement and thresholding (\textbf{C2}), and a variance signal that is informative on anomalies but inflated by noise on normal points (\textbf{C3}). The components below address them in turn.

\begin{figure*}[!t]
 \centering
 \includegraphics[width=\linewidth]{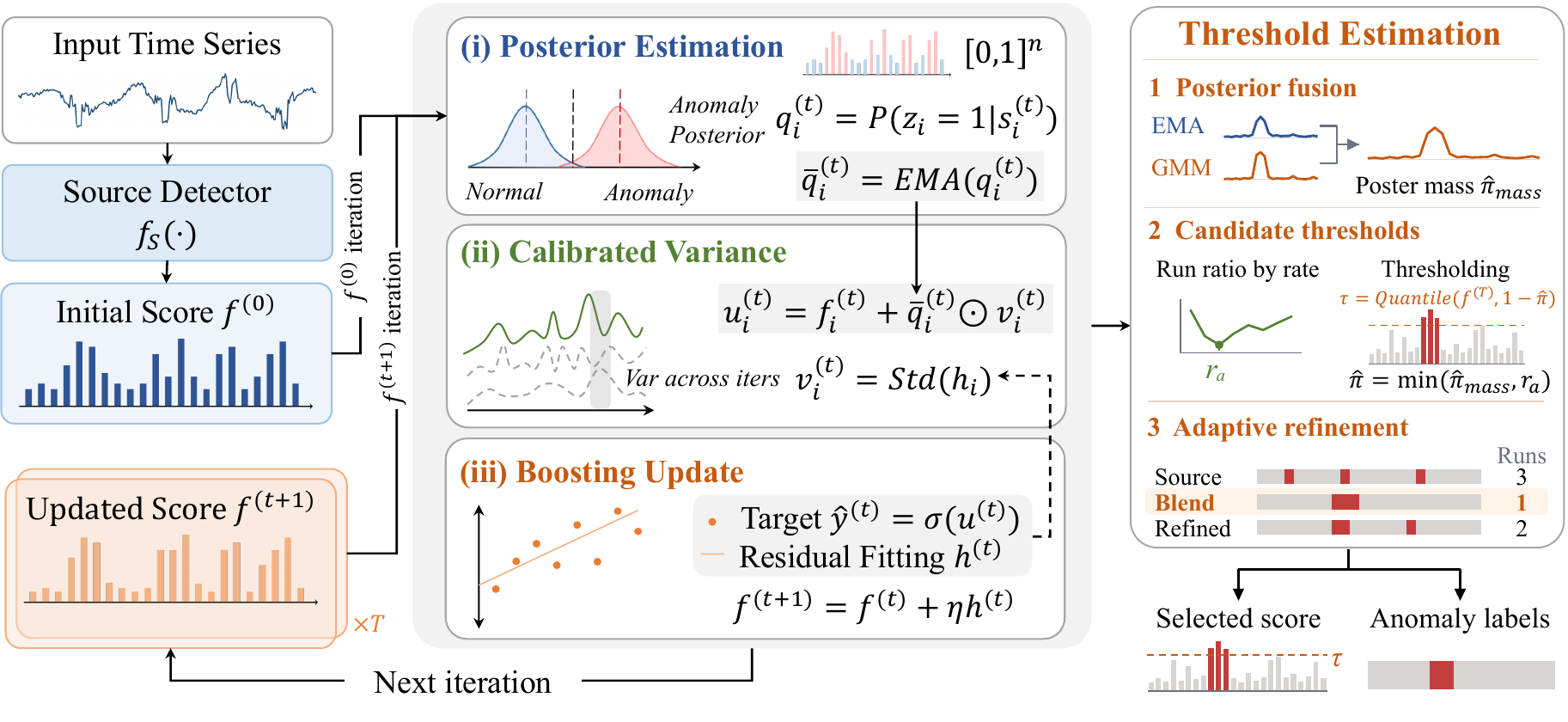}
 \caption{Overview of \model. Left: the black-box source detector provides the initial score $\mathbf{f}^{(0)}$. Middle: each iteration (i) estimates anomaly posteriors with a two-component GMM and smooths them by EMA, (ii) gates the prediction variance across iterations by the smoothed posterior, and (iii) fits a weak learner to the residual toward the calibrated target, producing $\mathbf{f}^{(t+1)}$. Right: after the loop, the fused posterior yields the posterior mass $\hat\pi_{\text{mass}}$, a temporal-coherence test caps it to set the threshold $\tau$, and adaptive refinement keeps the source, blended, or refined score whose decisions are most temporally coherent.}
 \label{fig:overview}
\end{figure*}

\subsection{Overview of \model}
\label{ssec:overview}

Fig.~\ref{fig:overview} outlines \model\ (Posterior-calibrated Variance Boosting). The min--max normalized source scores $\mathbf{f}^{(0)}$ initialize an iterative refinement loop that realizes the posterior--variance feedback of Section~\ref{sec:intro} through three components: (i) \emph{posterior estimation} (Section~\ref{ssec:posterior}) fits a two-component Gaussian mixture to standardized scores, yielding scale-invariant anomaly posteriors (\textbf{C1}); (ii) \emph{calibrated variance} (Section~\ref{ssec:calibration}) gates the prediction variance across iterations by the smoothed posterior, retaining it on likely anomalies while suppressing noise (\textbf{C3}); and (iii) the \emph{boosting update} (Section~\ref{ssec:boosting}) trains a residual-fitting weak learner toward the resulting target and updates the scores, which feed the next posterior estimate. After the loop, \emph{threshold estimation} (Section~\ref{ssec:threshold}) reuses the posteriors that drove refinement: it fuses them into an anomaly-rate estimate, caps that rate by temporal coherence to set the threshold, and selects per time series how much refinement to retain, thereby coupling refinement and thresholding (\textbf{C2}). Algorithm~\ref{alg:pvboost} summarizes the procedure.

\subsection{Posterior Estimation}
\label{ssec:posterior}

The loop runs for iterations $t = \{0, 1, \dots, T-1\}$ and first maps the current scores to a scale-invariant probabilistic representation. At iteration $t$, we standardize the current scores as $\mathbf{s}^{(t)} = (\mathbf{f}^{(t)} - \mu)/\sigma$, removing detector-specific location and scale. We then fit a two-component Gaussian mixture model (GMM), $p(s_i^{(t)}) = \sum_{k \in \{0,1\}} \pi_k \mathcal{N}(s_i^{(t)}; \mu_k, \sigma_k^2)$, and designate the higher-mean component as anomalous, $k^* = \arg\max_k \mu_k$. The anomaly posterior at each time step $i$ is $q_i^{(t)} = P(z_i = 1 \mid s_i^{(t)}; \boldsymbol{\theta}^{(t)})$, where $z_i \in \{0,1\}$ indicates membership in the anomalous component and $\boldsymbol{\theta}^{(t)} = \{\pi_k, \mu_k, \sigma_k^2\}_{k \in \{0,1\}}$ denotes the GMM parameters fitted at iteration $t$.

By combining z-score normalization with a two-component mixture, the posterior $\mathbf{q}^{(t)} \in [0,1]^n$ depends only on the \emph{relative} structure of the score distribution rather than its absolute scale, making it comparable across heterogeneous detectors and datasets (\textbf{C1}). The two-component design is principled for three reasons: (i) the components represent soft normal and anomalous classes, matching the binary task and identifying anomalies by the higher mean; (ii) avoiding fragmentation preserves the direct mapping from mixture mass to anomaly probability required for gating and thresholding; and (iii) restricting mixture complexity regularizes against overfitting to real-world TSAD score characteristics, such as heavy tails and quasi-periodic secondary modes. Consistently, a Dirichlet-process mixture with adaptive component counts does not improve score quality in our ablation (Section~\ref{ssec:ablation}). Note that the mixture models the scalar \emph{detector score}, not the raw observations: spikes, level shifts, and variance changes can all fall in the same high-score component, so the mixture estimates the anomalous tail mass rather than distinguishing anomaly types. We reduce fitting costs by warm-starting EM from the previous iteration.

\noindent \textbf{Posterior momentum.}
A single GMM fit can be noisy, particularly in early iterations when the scores are still poorly calibrated. To prevent one such fit from dominating, we smooth the posterior with an exponential moving average (EMA) across iterations, which combines the current GMM posterior with the previous smoothed estimate:
\begin{equation}
\bar{q}_i^{(t)} = \beta \,\bar{q}_i^{(t-1)} + (1-\beta)\, q_i^{(t)},
\qquad \bar{q}_i^{(0)} = q_i^{(0)},
\label{eq:anomaly_posterior}
\end{equation}
where $\beta \in [0,1)$ controls the smoothing strength. Sustained confidence in normality drives $\bar{q}_i^{(t)}$ toward zero, while ambiguous points retain positive weight. The smoothed posterior serves two roles: it gates the variance signal (Section~\ref{ssec:calibration}), and determines the final threshold (Section~\ref{ssec:threshold}).

\subsection{Calibrated Variance}
\label{ssec:calibration}

The second component converts the posterior into a refinement signal. We build this signal from prediction variance: anomalous patterns are intrinsically harder to model and tend to exhibit higher variance under successive refinement, while normal patterns stabilize quickly~\citep{tifrea2022semi,ye2023uadb}. Let $\mathcal{H}^{(t)} = \{\mathbf{f}^{(0)}, \mathbf{h}^{(0)}, \dots, \mathbf{h}^{(t-1)}\}$ collect the source score and the outputs of the weak learners trained so far (Section~\ref{ssec:boosting}). The per-step variance is
$v_i^{(t)} = \mathrm{Std}\big(\{h_i : \mathbf{h} \in \mathcal{H}^{(t)}\}\big)$;
at $t = 0$ the set contains only the source score, so $v_i^{(0)} = 0$ and the variance signal starts from the next iteration.

Variance alone, however, is a double-edged signal (\textbf{C3}): it surfaces genuine model disagreement on anomalous points, but is equally inflated by spurious fluctuations and weak-learner noise on normal points. We therefore gate it by the smoothed posterior, which yields the calibrated score
\begin{equation}
u_i^{(t)} = f_i^{(t)} + \bar{q}_i^{(t)}\, v_i^{(t)}.
\label{eq:calibrated}
\end{equation}
The gate suppresses the variance as $\bar{q}_i^{(t)} \to 0$ (confidently normal), preventing noise amplification, and fully preserves it as $\bar{q}_i^{(t)} \to 1$ (confidently anomalous). The two signals are complementary: the posterior indicates \emph{where} prediction variance is informative, and the variance indicates \emph{how much} the anomaly score should move.

\subsection{Boosting Update}
\label{ssec:boosting}

The third component closes the loop by moving the scores toward the calibrated signal. We standardize $\mathbf{u}^{(t)}$ and pass it through a sigmoid to obtain a bounded pseudo-target $\hat{y}_i^{(t)} = \sigma\big((u_i^{(t)} - \mu_u)/\sigma_u\big) \in [0,1]$, where $\mu_u$ and $\sigma_u$ are the mean and standard deviation of $\mathbf{u}^{(t)}$, and define the residual $r_i^{(t)} = \hat{y}_i^{(t)} - f_i^{(t)}$. A weak learner $h^{(t)}$, a small MLP on sliding windows of the raw time series (Section~\ref{ssec:implementation}), is trained to fit $\mathbf{r}^{(t)}$, and the score is updated additively,
\begin{equation}
\mathbf{f}^{(t+1)} = \mathbf{f}^{(t)} + \eta\, \mathbf{h}^{(t)},
\label{eq:update}
\end{equation}
where $\eta \in (0,1]$ is the learning rate.

Residual fitting distinguishes \model\ from booster-style frameworks such as UADB~\citep{ye2023uadb}, which train each weak learner to regress the teacher score directly. By learning the incremental correction $\hat{\mathbf{y}}^{(t)} - \mathbf{f}^{(t)}$, \model\ avoids repeatedly reconstructing the entire score surface and concentrates learner capacity on discrepancies between the current scores and the pseudo-target: points already aligned with it have near-zero residuals, whereas those with larger discrepancies receive stronger corrections. This gradient-style update uses $\eta$ to control the magnitude of each refinement step. The two normalizations play complementary roles: z-scoring before the GMM fit removes detector-specific location and scale while preserving distributional shape, whereas the standardized sigmoid gives the pseudo-target a consistent, bounded range across iterations. The updated scores $\mathbf{f}^{(t+1)}$ enter the next posterior estimate, so refined scores sharpen the posteriors, which in turn enable more selective gating and more targeted refinement.

\noindent \textbf{Stabilizing the loop.}
Besides posterior momentum described in Section~\ref{ssec:posterior}, two mechanisms keep the unsupervised loop reliable.
\textit{(i) Variance-reduced weak learners.} Each $h^{(t)}$ is the average prediction of a $K$-fold ensemble trained on $\mathbf{r}^{(t)}$, which reduces the variance of the weak-learner output and prevents the loop from amplifying overfitting noise into the variance signal $v_i^{(t)}$.
\textit{(ii) Posterior-drift early stopping.} We monitor $\Delta^{(t)} = \tfrac{1}{n}\sum_i |q_i^{(t)} - q_i^{(t-1)}|$ and terminate when $\Delta^{(t)}$ stays below a tolerance $\epsilon$ for $P$ consecutive iterations, indicating that the loop has reached a fixed point; otherwise the loop runs for $T$ iterations. We write $\mathbf{f}^{(T)}$ for the final score in either case.

\subsection{Adaptive Threshold Estimation}
\label{ssec:threshold}

Thresholding in \model\ is not a separate post-hoc step: it reads out the same posteriors that drove refinement, addressing \textbf{C2} by construction. It proceeds in three steps (Fig.~\ref{fig:overview}, right).

\noindent \textbf{Posterior fusion.}
We blend two complementary posteriors: the EMA posterior $\bar{\mathbf{q}}$ accumulated along the loop, and a snapshot posterior $\mathbf{q}^{\mathrm{snap}}$ obtained by refitting a GMM on the final scores $\mathbf{f}^{(T)}$, giving $q_i^{\mathrm{final}} = \beta\, \bar{q}_i + (1-\beta)\, q_i^{\mathrm{snap}}$. The EMA term integrates evidence across iterations and is robust to local fluctuations, while the snapshot reflects the sharpest separation achieved by the refined scores. The posterior mass $\hat\pi_{\text{mass}} = \mathrm{clip}\big(\tfrac{1}{n}\sum_i q_i^{\mathrm{final}},\, 0.001,\, 0.15\big)$ is a natural estimate of the anomaly proportion, but on its own it has no notion of \emph{rarity}: at EM convergence it equals the mixing weight of the anomaly component, and a two-component fit to a unimodal score histogram simply bisects the bulk (on pure Gaussian noise it returns the $0.15$ cap).

\noindent \textbf{Candidate thresholds.}
We therefore cap the posterior mass with a temporal-coherence test on the refined score. For a candidate rate $r$, let $C(r)$ be the number of contiguous runs of $\{i : f_i^{(T)} \geq \mathrm{Quantile}(\mathbf{f}^{(T)}, 1-r)\}$ in time order, and $E_0(r) = k(n-k+1)/n$ with $k = \lceil rn \rceil$ the expected number of runs when the same $k$ points are placed at random. Then
\begin{equation}
\hat\pi = \min\big(\hat\pi_{\text{mass}},\; r_{\text{frag}}\big), \qquad
r_{\text{frag}} = \arg\min_{r \in \mathcal{R}} \; C(r) / E_0(r),
\label{eq:pihat}
\end{equation}
where $\mathcal{R}$ is a log-spaced grid of $36$ rates in $[0.002, 0.4]$. The posterior proposes a mass, and the test caps it at the rate beyond which newly flagged points stop extending segments and start landing as isolated noise. On i.i.d.\ noise, $C(r)/E_0(r) \approx 1$ at every rate: the test finds no segment structure and prefers no particular rate, so it is informative only when anomalies form contiguous segments. The decision threshold is $\tau = \mathrm{Quantile}(\mathbf{f}^{(T)},\, 1-\hat\pi)$, yielding predictions $p_i = \mathbf{1}[f_i^{(T)} \geq \tau]$.

\begin{algorithm}[!t]
\caption{\model}
\label{alg:pvboost}
\begin{algorithmic}[1]
\Require Source scores $\mathbf{f}^{(0)} \in \mathbb{R}^n$;
max iterations $T$;
EMA momentum $\beta$;
learning rate $\eta$;
patience $P$; tolerance $\epsilon$.
\Ensure Output score $\mathbf{b}_{a^\star}$ and predictions $\mathbf{p}$.

\State $\mathcal{H} \gets [\mathbf{f}^{(0)}]$;\ $c \gets 0$
\Comment{\textit{Refinement loop}}
\For{$t = 0, 1, \dots, T-1$}
    \State $\mathbf{s}^{(t)} \gets \mathrm{ZScore}(\mathbf{f}^{(t)})$;\ \ fit $2$-component GMM on $\mathbf{s}^{(t)}$
    \State $\mathbf{q}^{(t)} \gets P(z = 1 \mid \mathbf{s}^{(t)};\, \boldsymbol{\theta}^{(t)})$
        \Comment{Anomaly posterior}
    \State $\bar{\mathbf{q}} \gets \mathbf{q}^{(0)}$ \textbf{if} $t = 0$ \textbf{else} $\beta\, \bar{\mathbf{q}} + (1-\beta)\, \mathbf{q}^{(t)}$
        \Comment{Eq.~\ref{eq:anomaly_posterior}}
    \If{$t > 0$ \textbf{and} $\tfrac{1}{n}\|\mathbf{q}^{(t)} - \mathbf{q}^{(t-1)}\|_1 < \epsilon$}
        \State $c \gets c + 1$;\ \textbf{if} $c \geq P$ \textbf{break}
        \Comment{Early stopping}
    \Else \ $c \gets 0$
    \EndIf
    \State $\mathbf{v}^{(t)} \gets \mathrm{Std}(\mathcal{H})$;\ \ $\mathbf{u}^{(t)} \gets \mathbf{f}^{(t)} + \bar{\mathbf{q}} \odot \mathbf{v}^{(t)}$
        \Comment{Eq.~\ref{eq:calibrated}}
    \State $\hat{\mathbf{y}}^{(t)} \gets \sigma\big(\mathrm{ZScore}(\mathbf{u}^{(t)})\big)$;\ \ train $h^{(t)}$ on $\hat{\mathbf{y}}^{(t)} - \mathbf{f}^{(t)}$
    \State $\mathbf{f}^{(t+1)} \gets \mathbf{f}^{(t)} + \eta\, \mathbf{h}^{(t)}$;\ \ append $\mathbf{h}^{(t)}$ to $\mathcal{H}$
        \Comment{Eq.~\ref{eq:update}}
\EndFor
\State Let $\mathbf{f}^{(T)}$ denote the last refined score
\Comment{\textit{Threshold estimation}}
\State Fit fresh GMM on $\mathbf{f}^{(T)}$ to obtain snapshot posterior $\mathbf{q}^{\mathrm{snap}}$
\State $\mathbf{q}^{\mathrm{final}} \gets \beta\, \bar{\mathbf{q}} + (1-\beta)\, \mathbf{q}^{\mathrm{snap}}$;\ \ $\hat\pi_{\text{mass}} \gets \mathrm{clip}(\tfrac{1}{n}\sum_i q_i^{\mathrm{final}}, 0.001, 0.15)$
\For{$a \in \mathcal{A}$}
    \Comment{Adaptive refinement}
    \State $\mathbf{b}_a \gets (1-a)\,\tilde{\mathbf{f}}^{(0)} + a\,\tilde{\mathbf{f}}^{(T)}$
        \Comment{$\mathbf{b}_0 = \mathbf{f}^{(0)}$, $\mathbf{b}_1 = \mathbf{f}^{(T)}$}
    \State $\hat\pi_a \gets \min(\hat\pi_{\text{mass}}, r_{\text{frag}})$ on $\mathbf{b}_a$
        \Comment{Eq.~\ref{eq:pihat}}
    \State $D_a \gets \{i : b_{a,i} \geq \mathrm{Quantile}(\mathbf{b}_a,\, 1-\hat\pi_a)\}$
\EndFor
\State $a^\star \gets \arg\min_{a \in \mathcal{A}} C(D_a)/E_0(|D_a|)$;\ \ $\mathbf{p} \gets \mathbf{1}[i \in D_{a^\star}]$
\Comment{Eq.~\ref{eq:gate}}
\State \Return $\mathbf{b}_{a^\star}, \mathbf{p}$
\end{algorithmic}
\end{algorithm}

\noindent \textbf{Adaptive refinement.}
A source score that already separates anomalies well needs little refinement, and refining it can only add noise from the weak learners. \model\ therefore decides per time series how much of the refinement to keep, using the same coherence statistic as the threshold. For $a \in \mathcal{A} = \{0, 0.25, 0.5, 0.75, 1\}$, let $\mathbf{b}_a = (1-a)\,\tilde{\mathbf{f}}^{(0)} + a\,\tilde{\mathbf{f}}^{(T)}$, where $\tilde{\cdot}$ denotes min--max scaling followed by z-scoring, and the endpoints are the source ($\mathbf{b}_0 = \mathbf{f}^{(0)}$) and refined ($\mathbf{b}_1 = \mathbf{f}^{(T)}$) scores. Each candidate is thresholded with Eq.~\ref{eq:pihat}, using the source-score posterior $\mathbf{q}^{(0)}$ for $a = 0$ and $\mathbf{q}^{\mathrm{final}}$ otherwise, which gives a decision set $D_a$. \model\ returns the candidate whose decisions are most temporally coherent:
\begin{equation}
a^\star = \arg\min_{a \in \mathcal{A}} \; C(D_a) \,/\, E_0(|D_a|),
\label{eq:gate}
\end{equation}
where $C(D)$ counts the contiguous runs of $D$ and ties go to the larger $a$. The output score is $\mathbf{b}_{a^\star}$ and the predictions are $\mathbf{1}[i \in D_{a^\star}]$. Eq.~\ref{eq:gate} mirrors Eq.~\ref{eq:pihat}: the threshold picks the rate whose decisions are most coherent, and Eq.~\ref{eq:gate} picks the refinement strength by the same criterion. It adds no parameter and needs no rerun of the loop. 

\subsection{Implementation Details}
\label{ssec:implementation}

\begin{table}[!t]
\centering
\footnotesize
\setlength{\tabcolsep}{4pt}
\caption{Hyperparameters of \model, shared across all detectors and time series.}
\label{tb:hyperparams}
\fitbox{%
\begin{tabular}{l|l|l}
\toprule
Component & Hyperparameter & Value \\
\midrule
\multirow{5}{*}{Loop} & Max.\ iterations $T$ & $10$ \\
& Learning rate $\eta$ & $0.1$ \\
& EMA momentum $\beta$ & $0.7$ \\
& Patience $P$ & $3$ \\
& Drift tolerance $\epsilon$ & $10^{-3}$ \\
\midrule
\multirow{5}{*}{Weak learner} & Window $w$ & ACF period, lags $3$--$400$ (else $125$) \\
& Ensemble & $K = 3$ contiguous folds \\
& MLP & $3$ layers, width $128$, GELU \\
& Optimizer & Adam, lr $10^{-3}$, batch $256$ \\
& Budget & $10$ epochs $\times$ $10{,}000$ points \\
\midrule
\multirow{2}{*}{GMM} & Components & $2$ \\
& EM steps & $30$ (warm start); $100$ (snapshot) \\
\midrule
\multirow{3}{*}{Threshold} & Clip bounds on $\hat\pi_{\text{mass}}$ & $[0.001, 0.15]$ \\
& Rate grid $\mathcal{R}$ & $36$ log-spaced in $[0.002, 0.4]$ \\
& Strengths $\mathcal{A}$ & $\{0, 0.25, 0.5, 0.75, 1\}$ \\
\bottomrule
\end{tabular}}
\end{table}

\noindent\textbf{Weak learners.} The weak learners, unlike the GMM and the threshold, see the raw time series, so that similar local patterns receive similar corrections, which the score alone cannot provide. Each channel is min--max scaled, and time step $i$ is represented by the flattened window $[x_{i-w+1}, \dots, x_i] \in \mathbb{R}^{wd}$, zero-padded for $i < w$. The window length $w$ is the dominant period, i.e., the highest local maximum of the autocorrelation function, with a fallback of $w = 125$ when none exists or it exceeds $300$. Each $h^{(t)}$ averages $K$ MLPs, each fit to $\mathbf{r}^{(t)}$ with MSE on two of three contiguous folds and kept at the epoch with the lowest held-out loss.

\noindent\textbf{Hyperparameters.} Table~\ref{tb:hyperparams} lists all hyperparameters; a single configuration is used for every detector and time series, without per-detector or per-dataset tuning. Most values are inherited rather than tuned. The weak learners (e.g., MLP, optimizer, training budget) use the defaults of UADB's~\citep{ye2023uadb} official implementation, so the two boosters differ only in their update rule. $\eta = 0.1$ is the common shrinkage of gradient boosting, and the rate cap $0.15$ equals $\gamma$GMM's~\citep{perini2023estimating} default upper bound on contamination. $P$ and $\epsilon$ only govern early stopping, and \model\ is insensitive to $\beta$ (Fig.~\ref{fig:hp_sensitivity}). The grids $\mathcal{R}$ and $\mathcal{A}$ set only the resolution: the rate and the refinement strength are selected per time series by the label-free coherence criterion, which has no fitted parameter.

\noindent\textbf{Illustrative example.} Consider a time series with a few sustained anomalous segments and a noisy source score, on which the segments are only slightly elevated. Early posteriors are diffuse, so the EMA keeps moderate weight on both the segments and the noisy normal peaks. The weak learners disagree most on the segments, whose patterns are harder to fit; the gated variance therefore raises the pseudo-target there, while low posteriors suppress the variance on confidently normal points. Each update lifts the segments further, the next GMM fit separates them more sharply, and the loop stops once the posteriors stabilize. The posterior mass of the refined score still overestimates the anomaly rate, since the anomalous component also absorbs part of the normal tail; the fragmentation test caps it at the rate where the flagged points stop extending the segments. Finally, the refined decision set forms a few long runs, whereas the source decision set is scattered, so Eq.~\ref{eq:gate} keeps full refinement ($a^\star = 1$). Had the source score already isolated the segments, its decision set would be the most coherent and \model\ would return it unchanged ($a^\star = 0$). Section~\ref{ssec:case_study} traces both cases on real time series.

\section{Experiments}
\label{sec:exp}

In this section, we first describe the experimental setup (Section~\ref{ssec:setup}) and then evaluate \model\ along the research questions listed in Section~\ref{ssec:results}.

\subsection{Experimental Setup}
\label{ssec:setup}

\noindent \textbf{Datasets.}
To mitigate mislabeling, bias, and limited realism in TSAD benchmarks~\citep{wu2021current,liu2024elephant}, we use TSB-AD~\citep{liu2024elephant}, a large-scale, curated benchmark covering diverse anomaly patterns and data characteristics. Its evaluation set contains $350$ univariate (TSB-AD-U) and $180$ multivariate (TSB-AD-M) series across nine domains: facility ($133$ series)~\citep{ahmad2017unsupervised,10.1145/3292500.3330672,wu2021current,Jacob2021Exathlon}, sensor ($110$)~\citep{hundman2018detecting,ahmed2017wadi,von2018anomaly,filonov2016multivariate,moritz2018gecco,mathur2016swat}, medical ($90$)~\citep{goldberger2000physiobank,greenwald_improved_1990}, web services ($64$)~\citep{wu2021current,ahmad2017unsupervised,zhang2022efficient,IOPS,si2024timeseriesbench}, human activity ($51$)~\citep{bachlin2009wearable,roggen2010collecting}, synthetic ($39$)~\citep{yahoo,lai2021revisiting,fleith2023cats,markus_thill_2020_3762385,boniol2021sand}, environment ($29$)~\citep{wu2021current,tao_dataset}, finance ($9$)~\citep{tran2016distance,sharafaldin2018toward}, and traffic ($5$)~\citep{ahmad2017unsupervised}. True anomaly ratios are small and spread over two orders of magnitude: the 5th/50th/95th percentiles of the true ratio $\pi^*$ are $0.07\%$/$2.2\%$/$12.9\%$ on TSB-AD-U and $0.48\%$/$3.8\%$/$12.7\%$ on TSB-AD-M. All experiments are fully unsupervised: labels are used only for evaluation.

\begin{table*}[!t]
\centering
\small
\setlength{\tabcolsep}{3pt}
\renewcommand{\arraystretch}{1.05}
\caption{VUS-PR and point-wise F on TSB-AD-U (350 series) and TSB-AD-M (180 series); \model\ reports three-seed means. Small numbers: relative change over Src (VUS-PR) or $3\sigma$ (F), with {\color{impup}green} a gain and {\color{impdn}red} a loss. `Imp.': relative change of the $16$-detector averages.}

\resizebox{\textwidth}{!}{
\begin{tabular}{ll|ccc|ccccc|ccc|ccccc}
\toprule
\multirow{3}{*}{} & \multirow{3}{*}{Method}
& \multicolumn{8}{c|}{TSB-AD-U}
& \multicolumn{8}{c}{TSB-AD-M} \\
\cmidrule(lr){3-10} \cmidrule(lr){11-18}
&
& \multicolumn{3}{c}{VUS-PR}
& \multicolumn{5}{c}{F}
& \multicolumn{3}{c}{VUS-PR}
& \multicolumn{5}{c}{F} \\
\cmidrule(lr){3-5} \cmidrule(lr){6-10}
\cmidrule(lr){11-13} \cmidrule(lr){14-18}
&
& Src & UADB & \textbf{\model}
& 3$\sigma$ & POT & Top-15\% & $\gamma$GMM & \textbf{\model}
& Src & UADB & \textbf{\model}
& 3$\sigma$ & POT & Top-15\% & $\gamma$GMM & \textbf{\model} \\
\midrule

\multirow{7}{*}{\rotatebox{90}{Stats}}
& LOF           & 0.268 & 0.211\impn{21.2} & 0.290\impp{8.3} & 0.113 & 0.096 & 0.111 & 0.094 & 0.176\impp{55.6} & 0.146 & 0.230\impp{58.0} & 0.263\impp{80.3} & 0.052 & 0.057 & 0.092 & 0.087 & 0.201\impp{290} \\
& KNN           & 0.362 & 0.266\impn{26.4} & 0.364\impp{0.7} & 0.138 & 0.147 & 0.163 & 0.101 & 0.238\impp{72.2} & 0.190 & 0.273\impp{43.8} & 0.278\impp{46.7} & 0.069 & 0.091 & 0.121 & 0.121 & 0.212\impp{208} \\
& KMeansAD      & 0.374 & 0.287\impn{23.1} & 0.375\impp{0.4} & 0.119 & 0.155 & 0.161 & 0.116 & 0.211\impp{76.7} & 0.303 & 0.317\impp{4.7} & 0.344\impp{13.7} & 0.131 & 0.135 & 0.167 & 0.145 & 0.252\impp{93.2} \\
& OCSVM         & 0.235 & 0.224\impn{4.7} & 0.242\impp{2.8} & 0.080 & 0.088 & 0.113 & 0.068 & 0.165\impp{106} & 0.270 & 0.291\impp{7.6} & 0.281\impp{4.2} & 0.098 & 0.093 & 0.173 & 0.090 & 0.197\impp{102} \\
& HBOS          & 0.233 & 0.233\impp{0.3} & 0.234\impp{0.5} & 0.095 & 0.095 & 0.131 & 0.100 & 0.164\impp{73.3} & 0.195 & 0.193\impn{1.3} & 0.201\impp{3.1} & 0.085 & 0.078 & 0.139 & 0.076 & 0.139\impp{62.1} \\
& IForest       & 0.227 & 0.250\impp{10.4} & 0.228\impp{0.4} & 0.077 & 0.079 & 0.139 & 0.074 & 0.164\impp{114} & 0.206 & 0.221\impp{7.3} & 0.211\impp{2.7} & 0.099 & 0.074 & 0.181 & 0.104 & 0.167\impp{68.2} \\
& PCA           & 0.426 & 0.326\impn{23.4} & 0.428\impp{0.4} & 0.235 & 0.171 & 0.234 & 0.215 & 0.326\impp{39.1} & 0.312 & 0.303\impn{3.1} & 0.312\impn{0.2} & 0.179 & 0.091 & 0.249 & 0.222 & 0.296\impp{65.4} \\

\midrule

\multirow{9}{*}{\rotatebox{90}{NN}}
& LSTMAD        & 0.329 & 0.262\impn{20.4} & 0.333\impp{1.1} & 0.169 & 0.139 & 0.179 & 0.179 & 0.226\impp{34.0} & 0.309 & 0.290\impn{6.0} & 0.300\impn{2.8} & 0.153 & 0.116 & 0.224 & 0.216 & 0.247\impp{60.9} \\
& PatchTST      & 0.286 & 0.281\impn{1.5} & 0.309\impp{8.1} & 0.090 & 0.071 & 0.145 & 0.166 & 0.189\impp{111} & 0.252 & 0.269\impp{6.8} & 0.295\impp{17.3} & 0.046 & 0.037 & 0.182 & 0.168 & 0.215\impp{370} \\
& AutoEncoder   & 0.273 & 0.236\impn{13.6} & 0.273\impn{0.2} & 0.100 & 0.100 & 0.138 & 0.108 & 0.174\impp{74.2} & 0.298 & 0.309\impp{3.4} & 0.298\impz & 0.134 & 0.073 & 0.220 & 0.177 & 0.274\impp{105} \\
& OmniAnomaly   & 0.296 & 0.268\impn{9.5} & 0.301\impp{1.5} & 0.147 & 0.107 & 0.174 & 0.153 & 0.219\impp{48.6} & 0.323 & 0.276\impn{14.4} & 0.327\impp{1.2} & 0.127 & 0.110 & 0.199 & 0.157 & 0.235\impp{85.4} \\
& TimesNet      & 0.283 & 0.282\impn{0.6} & 0.303\impp{6.9} & 0.093 & 0.068 & 0.122 & 0.142 & 0.176\impp{88.5} & 0.191 & 0.231\impp{20.9} & 0.248\impp{29.6} & 0.046 & 0.035 & 0.145 & 0.119 & 0.197\impp{331} \\
& AnomalyTrans. & 0.126 & 0.275\impp{119} & 0.260\impp{107} & 0.024 & 0.025 & 0.083 & 0.041 & 0.181\impp{642} & 0.123 & 0.235\impp{91.1} & 0.226\impp{84.2} & 0.020 & 0.032 & 0.093 & 0.043 & 0.169\impp{747} \\
& TranAD        & 0.264 & 0.255\impn{3.3} & 0.279\impp{5.6} & 0.101 & 0.084 & 0.147 & 0.128 & 0.189\impp{87.4} & 0.295 & 0.280\impn{5.2} & 0.296\impp{0.1} & 0.119 & 0.093 & 0.189 & 0.166 & 0.224\impp{87.6} \\
& Chronos-2     & 0.296 & 0.250\impn{15.6} & 0.335\impp{13.2} & 0.146 & 0.115 & 0.136 & 0.161 & 0.221\impp{51.5} & 0.218 & 0.274\impp{25.6} & 0.281\impp{28.8} & 0.084 & 0.037 & 0.176 & 0.162 & 0.255\impp{205} \\
& Toto-2.0      & 0.294 & 0.256\impn{12.7} & 0.335\impp{14.2} & 0.154 & 0.115 & 0.133 & 0.151 & 0.213\impp{38.4} & 0.212 & 0.273\impp{29.2} & 0.280\impp{32.1} & 0.086 & 0.042 & 0.166 & 0.160 & 0.260\impp{205} \\

\midrule

\textbf{Avg}
&
& 0.286 & 0.260 & \textbf{0.306} & 0.118 & 0.103 & 0.144 & 0.125 & \textbf{0.202} & 0.240 & 0.267 & \textbf{0.278} & 0.095 & 0.075 & 0.170 & 0.138 & \textbf{0.221} \\

\textbf{Imp.}
&
&  & \textcolor{impdn}{-8.9\%} & \textcolor{impup}{\textbf{+6.9\%}} &  & \textcolor{impdn}{-12.1\%} & \textcolor{impup}{+22.8\%} & \textcolor{impup}{+6.1\%} & \textcolor{impup}{\textbf{+71.9\%}} &  & \textcolor{impup}{+11.0\%} & \textcolor{impup}{\textbf{+15.6\%}} &  & \textcolor{impdn}{-21.6\%} & \textcolor{impup}{+78.0\%} & \textcolor{impup}{+45.0\%} & \textcolor{impup}{\textbf{+132.1\%}} \\

\bottomrule
\end{tabular}
}
\label{tb:performance_overview_main}
\end{table*}

\noindent \textbf{TSAD Algorithms.}
To assess the model-agnostic applicability of \model, we evaluate representative detectors spanning major TSAD categories~\citep{schmidl2022anomaly,liu2024elephant,paparrizos2025advances}. Classical methods include proximity-based LOF~\citep{breunig2000lof} and KNN~\citep{ramaswamy2000efficient}, clustering-based KMeansAD~\citep{yairi2001fault}, distribution-based OCSVM~\citep{scholkopf_support_1999} and HBOS~\citep{goldstein2012histogram}, tree-based IForest~\citep{liu2008isolation}, and encoding-based PCA~\citep{aggarwal_outlier_2017}. Neural methods include forecasting-based LSTMAD~\citep{malhotra_long_2015}, PatchTST~\citep{nie2022time}, and the pretrained time-series forecasters Chronos-2~\citep{ansari2025chronos2} and Toto-2.0~\citep{cohen2025toto}, alongside reconstruction-based AutoEncoder~\citep{sakurada2014anomaly}, OmniAnomaly~\citep{10.1145/3292500.3330672}, TranAD~\citep{tuli2022tranad}, TimesNet~\citep{wu2022timesnet}, and AnomalyTransformer~\citep{xu2021anomaly}. Together, these models span diverse statistical approaches and neural architectures, including CNNs, LSTMs, and Transformers. We select representative rather than exhaustive detectors to assess whether boosting and thresholding consistently improve performance across heterogeneous assumptions and architectures. For time-series foundation models, Chronos-2 and Toto-2.0 run zero-shot as one-step-ahead forecasters that score each point by its squared error to the median forecast, following TSB-AD's protocol for Chronos; on TSB-AD-M, the channels of each window are forecast jointly.

\noindent \textbf{Baselines.}
For score refinement, we compare against original scores (Src) and UADB~\citep{ye2023uadb}, a variance-based booster, re-run from the official implementation with the same normalization and windowing as \model\ so that differences are attributable to the boosting mechanism. Thresholding baselines include the widely used $3\sigma$ rule~\citep{barnett1994outliers}; POT~\citep{siffer2017anomaly}, which models extreme score tails and whose hyperparameters we tune once on the TSB-AD tuning set; fixed quantiles flagging the top $10\%$ or $15\%$ of scores, with $15\%$ matching \model's rate cap; and $\gamma$GMM~\citep{perini2023estimating}, a Bayesian contamination estimator that fits a Dirichlet-process GMM to log-transformed scores and thresholds at the posterior-mean rate $\hat\gamma$. We run $\gamma$GMM's reference implementation with default hyperparameters; when it finds no admissible prior after $100$ refits it returns $\hat\gamma = 0$ and flags nothing. As label-using references, we report \emph{oracles} that threshold at the true ratio $\pi^*$ of each series, on the source or refined score, and at the F-optimal rate $r_{\text{opt}}$ of each series.

\noindent \textbf{Evaluation Measures.}
The two tasks are evaluated with different metrics. Score refinement, where \model\ is compared with Src and the boosting baseline UADB, changes the ranking of points, so it is measured with threshold-independent metrics. Following recent TSAD evaluation practices, we adopt VUS-PR~\citep{paparrizos2022volume,boniol2025vus} as the primary metric. VUS-PR accounts for temporal misalignment via buffer regions around anomaly boundaries, which makes it more robust than AUC-PR~\citep{davis2006relationship}, reported as a secondary metric. Thresholding, where \model\ is compared with $3\sigma$, POT, Top-$k\%$, $\gamma$GMM, and the oracles, produces binary decisions, so it is measured on the resulting predictions. We report the point-wise F-score and, to guard against domination by a few long anomalies, the range-based F-score (R-F1)~\citep{tatbul2018precision} and the affiliation F-score (Aff-F)~\citep{huet2022local}, all computed with the official TSB-AD~\citep{liu2024elephant} implementation.

\noindent \textbf{Implementation.}
All experiments run on a server with two AMD EPYC 7713 CPUs (64 cores each) and two NVIDIA A100 GPUs under Ubuntu 22.04. \model\ results are means over three seeds ($0$/$1$/$2$); source scores are fixed, so only the weak learners and GMM initialization change. \model\ denotes the full procedure, including the refinement-strength selection of Eq.~\ref{eq:gate}. The analyses of the rate rule, of where refinement helps, and the ablations isolate one component and therefore use the fully refined score ($a = 1$); we mark these numbers explicitly. To ensure reproducibility, code and experiment scripts are available~\citep{pvboost}.

\subsection{Research Questions and Overall Results}
\label{ssec:results}

We organize the evaluation around five research questions:
\begin{itemize}
    \item \textbf{(RQ1)}~Does \model\ improve score quality across diverse base detectors and domains?
    \item \textbf{(RQ2)}~How does the posterior-derived threshold compare with heuristic, Bayesian, and label-using oracle thresholds?
    \item \textbf{(RQ3)}~How does \model\ estimate the anomaly ratio, and how does the estimate translate into detection quality?
    \item \textbf{(RQ4)}~How do score refinement and thresholding each contribute, and where does refinement help most?
    \item \textbf{(RQ5)}~Is each component of the feedback loop necessary, and how sensitive is \model\ to its hyperparameters?
    \item \textbf{(RQ6)}~What does \model\ cost at runtime?
\end{itemize}

This section addresses RQ1 and the headline of RQ2; Sections~\ref{ssec:thresh}--\ref{ssec:runtime} address RQ2--RQ6 in turn, and Section~\ref{ssec:case_study} gives qualitative examples. 

\noindent \textbf{RQ1: \model\ improves mean score quality, with the largest gains for weak or noisy source scores.}
Table~\ref{tb:performance_overview_main} reports VUS-PR for score refinement and F-score for thresholding across $16$ base detectors. \model\ increases mean VUS-PR from $0.286$ to $0.306$ on TSB-AD-U ($+6.9\%$) and from $0.240$ to $0.278$ on TSB-AD-M ($+15.6\%$). The gains span statistical and neural detectors, with notable improvements for AnomalyTransformer ($+0.134$, U), LOF ($+0.117$, M), KNN ($+0.089$, M), PatchTST, TimesNet, Chronos-2, and Toto-2.0. \model\ outperforms UADB for $14$ detectors on TSB-AD-U and $12$ on TSB-AD-M. UADB improves mean VUS-PR by $11.0\%$ on TSB-AD-M and reduces it by $8.9\%$ on TSB-AD-U, falling below Src for $13$ of $16$ detectors.
Moreover, \model\ achieves these gains while largely preserving the performance of detectors with strong source scores. The largest detector-level VUS-PR declines are $0.2\%$ on TSB-AD-U (AutoEncoder) and $2.8\%$ on TSB-AD-M (LSTMAD). Selecting the refinement strength via Eq.~\ref{eq:gate} further yields significant VUS-PR gains over full refinement on both TSB-AD-U ($p = 2\times10^{-22}$) and TSB-AD-M ($p = 3\times10^{-5}$), showing the stability of the boosting and the effectiveness of adaptive refinement.

\begin{figure}[!t]
  \centering
  \includegraphics[width=\linewidth]{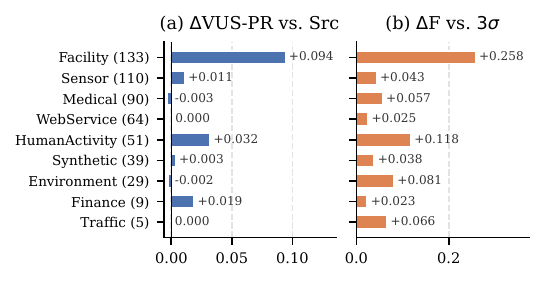}
  \vspace{-0.8cm}
  \caption{Average gain of \model\ by domain (number of time series, U and M combined): (a) VUS-PR over the source score; (b) F over $3\sigma$ on the source score. Means over $16$ detectors of the averaged U and M domain means.}
  \vspace{-0.3cm}
  \label{fig:domain_gain}
\end{figure}

In addition, mean AUC-PR also increases from $0.226$ to $0.247$ on TSB-AD-U and from $0.205$ to $0.242$ on TSB-AD-M. At the series level, the median change is zero, and similar proportions of series improve and decline ($44\%$ vs.\ $43\%$ on TSB-AD-U and $43\%$ vs.\ $40\%$ on TSB-AD-M). This variation suggests that the benefit of refinement depends on the anomaly evidence available in the source scores, a relationship examined in Section~\ref{ssec:when} (Fig.~\ref{fig:when_works}).
VUS-PR gains are concentrated in domains with greater room for improvement over the source scores, including \emph{Facility}, \emph{HumanActivity}, and \emph{Finance} as shown in Fig.~\ref{fig:domain_gain}(a). The complete \model\ procedure also improves mean F-score relative to the $3\sigma$ rule in every domain.

\noindent \textbf{RQ2: Posterior-derived thresholds substantially outperform heuristic baselines.}
As shown in Table~\ref{tb:performance_overview_main}, \model\ reaches an F of $0.202$ (U) and $0.221$ (M), $71.9\%$ and $132.1\%$ above $3\sigma$, whereas POT falls below $3\sigma$ on both benchmarks; \model\ outperform both on all $16$ detectors in both cases. Fixed Top-15\%, the rate \model\ uses when $\hat\pi$ reaches its cap, trails \model\ by $0.058$ (U) and $0.052$ (M) and on $16$ (U) and $14$ (M) detectors, so the cap alone does not explain the gain.

\subsection{Threshold Analysis (RQ2)}
\label{ssec:thresh}

\begin{table*}[!t]
\centering
\footnotesize
\renewcommand{\arraystretch}{0.9}
\setlength{\aboverulesep}{0.25ex}
\setlength{\belowrulesep}{0.35ex}
\caption{Thresholding rules on identical scores: point-wise F, range-based F1 (R-F1), affiliation F (Aff-F), point-wise recall (Rec.), and false-positive rate (FPR) at each rule's threshold (mean over $16$ detectors and three seeds; seed std $\leq 0.002$). Rows A--E form the score $\times$ threshold decomposition of Section~\ref{ssec:thresh}. Bold: best non-oracle rule on F, R-F1, and Aff-F. $^\ddagger$Flags nothing when no admissible prior is found ($40\%$ U / $29\%$ M of pairs). $^\S$One $\hat\gamma$ per series from all $16$ source scores.}
\label{tb:thresh_baselines}
\resizebox{\textwidth}{!}{
\begin{tabular}{cl|ccccc|ccccc}
\toprule
& & \multicolumn{5}{c|}{TSB-AD-U} & \multicolumn{5}{c}{TSB-AD-M} \\
& Rule & F & R-F1 & Aff-F & Rec. & FPR & F & R-F1 & Aff-F & Rec. & FPR \\
\midrule
\multicolumn{12}{l}{\textit{Source score}} \\
A & $3\sigma$ & 0.118 & 0.135 & 0.564 & 0.177 & 0.009 & 0.095 & 0.127 & 0.559 & 0.102 & 0.011 \\
 & POT & 0.103 & 0.131 & 0.629 & 0.127 & 0.018 & 0.075 & 0.110 & 0.564 & 0.131 & 0.079 \\
 & Top-10\% & 0.150 & 0.088 & 0.690 & 0.386 & 0.138 & 0.177 & 0.118 & 0.707 & 0.386 & 0.191 \\
 & Top-15\% & 0.144 & 0.075 & 0.689 & 0.449 & 0.188 & 0.170 & 0.104 & 0.706 & 0.452 & 0.241 \\
B & $\hat\pi$, Eq.~\ref{eq:pihat} & 0.176 & 0.126 & 0.697 & 0.368 & 0.127 & 0.187 & 0.135 & 0.696 & 0.370 & 0.177 \\
\midrule
\multicolumn{12}{l}{\textit{$\gamma$GMM~\cite{perini2023estimating} (posterior-mean contamination)}} \\
 & Source score, single detector$^\ddagger$ & 0.125 & 0.078 & 0.439 & 0.408 & 0.078 & 0.138 & 0.106 & 0.509 & 0.335 & 0.129 \\
 & Source score, stack of all 16 detectors$^\S$ & 0.149 & 0.101 & 0.673 & 0.283 & 0.071 & 0.141 & 0.111 & 0.537 & 0.265 & 0.094 \\
\midrule
\multicolumn{12}{l}{\textit{Refined score ($a = 1$)}} \\
C & $3\sigma$ & 0.132 & 0.140 & 0.557 & 0.185 & 0.008 & 0.122 & 0.131 & 0.550 & 0.129 & 0.011 \\
 & Top-10\% & 0.166 & 0.100 & 0.693 & 0.358 & 0.096 & 0.201 & 0.125 & \textbf{0.710} & 0.325 & 0.094 \\
D & $\hat\pi$, Eq.~\ref{eq:pihat} & 0.198 & 0.143 & \textbf{0.701} & 0.360 & 0.099 & 0.218 & 0.157 & 0.693 & 0.330 & 0.095 \\
\midrule
E & \textbf{\model} ($\hat\pi$ + refinement strength, Eq.~\ref{eq:gate}) & \textbf{0.202} & \textbf{0.151} & \textbf{0.701} & 0.357 & 0.095 & \textbf{0.221} & \textbf{0.166} & 0.681 & 0.327 & 0.097 \\
\midrule
\multicolumn{12}{l}{\textit{Oracle (uses labels)}} \\
 & True ratio $\pi^*$, source score & 0.222 & 0.149 & 0.697 & 0.246 & 0.060 & 0.207 & 0.146 & 0.694 & 0.280 & 0.113 \\
 & True ratio $\pi^*$, refined score & 0.240 & 0.158 & 0.698 & 0.242 & 0.034 & 0.244 & 0.169 & 0.695 & 0.244 & 0.035 \\
\bottomrule
\end{tabular}}
\end{table*}

\begin{figure}[!t]
  \centering
  \includegraphics[width=\linewidth]{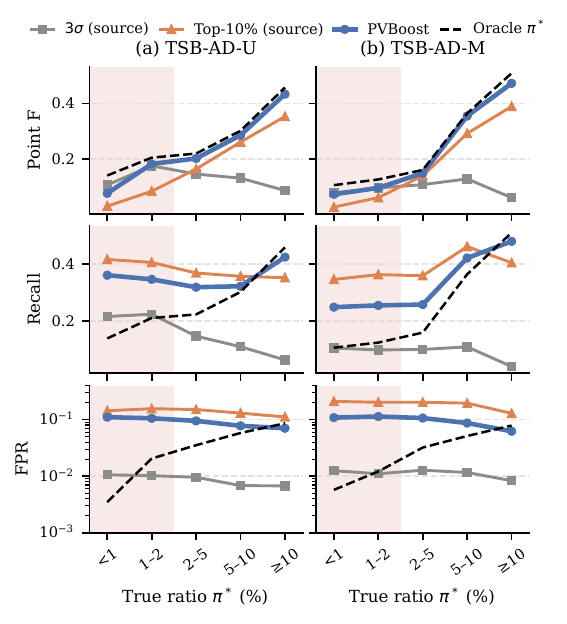}
  \vspace{-0.8cm}
  \caption{Point F, recall, and false-positive rate (FPR, log scale) by true anomaly ratio $\pi^*$, pooled over (detector, series) pairs and three seeds. $3\sigma$ and Top-10\% threshold the source score; \model\ is the default procedure (Eq.~\ref{eq:gate}); the oracle thresholds the refined score at $\pi^*$. Shading marks $\pi^* < 2\%$.}
  \label{fig:pihat_bucket}
  \vspace{-0.3cm}
\end{figure}

Table~\ref{tb:thresh_baselines} compares thresholding rules applied to identical scores, and Fig.~\ref{fig:pihat_bucket} breaks the comparison down by the true anomaly ratio $\pi^*$. All values are means over $16$ detectors and three seeds; across seeds, the average F and VUS-PR of \model\ vary by less than $0.8\%$.

\noindent \textbf{Comparison with thresholding baselines.}
\model\ (row~E of Table~\ref{tb:thresh_baselines}) achieves the best F and R-F1 on both TSB-AD-U and TSB-AD-M. It exceeds the strongest fixed rule, Top-10\% on the refined score, by $+0.036$ (U) and $+0.020$ (M) F per pair (Wilcoxon $p = 1.2\times10^{-49}$ and $4.2\times10^{-16}$) and by $+0.051$ / $+0.042$ R-F1 ($p < 10^{-30}$). Against the Bayesian $\gamma$GMM, \model\ wins on all $16$ detectors by $0.053$--$0.083$ F ($p < 10^{-59}$), whether $\gamma$GMM uses each detector's score or all $16$ jointly. Although $\gamma$GMM's rate is accurate when it is defined (mean absolute error $0.051$ / $0.043$ vs.\ $0.071$ / $0.070$ for $\hat\pi$ on the same pairs), it finds no admissible prior on $40\%$ (U) and $29\%$ (M) of pairs, whereas $\hat\pi$ always yields a threshold. Aff-F, which rewards proximity to every anomalous event, is nearly flat across rules that flag around $10\%$ of the points. These results support the \textbf{C1}-motivated design (Section~\ref{ssec:formulation}): the threshold adapts to each score distribution without the Gaussian-tail or extreme-value assumptions of $3\sigma$ and POT.

\noindent \textbf{Recall and false positives.}
The Rec.\ and FPR columns of Table~\ref{tb:thresh_baselines} show how each rule reaches its F. $3\sigma$ is the most conservative: it flags $1.3$--$1.5\%$ of the points, with the lowest FPR ($0.009$ U / $0.011$ M) but a recall of only $0.177$ / $0.102$. \model\ recovers two to three times as many anomalous points ($0.357$ / $0.327$) at an FPR of $0.095$ / $0.097$. Its precision matches that of the refined-score oracle ($0.229$ / $0.247$ vs.\ $0.240$ / $0.243$), while its recall is higher ($0.357$ / $0.327$ vs.\ $0.242$ / $0.244$), at a higher FPR than the oracle.

\noindent \textbf{Performance across anomaly ratios.}
Fig.~\ref{fig:pihat_bucket} shows that \model\ is strongest where anomalies are common enough to matter for detection. For $\pi^* \geq 2\%$, it is the best non-oracle rule and close to the oracle, with pooled F of $0.309$ vs.\ $0.119$ for $3\sigma$ on U and $0.297$ vs.\ $0.102$ on M. For $1\% \leq \pi^* < 2\%$, it matches $3\sigma$ ($0.181$ vs.\ $0.174$ U, $0.095$ vs.\ $0.094$ M). Across all buckets, \model\ has the highest recall of the label-free rules, including for $\pi^* < 1\%$ ($0.361$ vs.\ $0.216$ U, $0.249$ vs.\ $0.106$ M). In that range, $3\sigma$ attains a higher F ($0.105$ vs.\ $0.075$ U, $0.077$ vs.\ $0.071$ M) because it flags a near-constant $1\%$ of the points in every bucket; the same behavior costs it recall everywhere else (from $0.22$ to $0.06$ on U as $\pi^*$ grows).

\noindent \textbf{Comparison with label-using oracles.}
The oracle rows of Table~\ref{tb:thresh_baselines} threshold at the true ratio $\pi^*$. On TSB-AD-M, \model\ even exceeds the oracle that thresholds the \emph{source} score at $\pi^*$ ($0.221$ vs.\ $0.207$; on $8$ of $16$ detectors), because refinement repairs score rankings that no threshold on the source score can fix. On TSB-AD-U, this oracle is ahead ($0.222$ vs.\ $0.202$), mainly on detectors whose source scores are already strong (e.g., KMeansAD, LSTMAD).

\subsection{Anomaly-Ratio Estimation (RQ3)}
\label{ssec:pihat}

The threshold rests on the rate estimate $\hat\pi$ of Eq.~\ref{eq:pihat}, which combines the posterior mass with a temporal fragmentation test. We validate it on synthetic time series with known rates, then examine each term and the resulting decisions on TSB-AD.

\noindent \textbf{Synthetic validation.}
Across $20$ replicates of time series of length $20{,}000$, the estimate based solely on posterior mass reaches the upper bound of $0.15$ for i.i.d.\ Gaussian noise, AR($0.95$) noise, and noise with five planted $+3\sigma$ segments at each tested contamination rate. Incorporating the fragmentation term reduces $\hat\pi$ to $0.021$ on pure noise and yields estimates of $0.0034$, $0.0078$, $0.017$, $0.048$, and $0.102$ at planted contamination rates of $0.5\%$, $1\%$, $2\%$, $5\%$, and $10\%$, respectively. On AR($0.95$) noise, replacing the analytic null in Eq.~\ref{eq:pihat} with a surrogate null yields $\hat\pi = 0.005$. This result favors the surrogate null for strongly autocorrelated scores.

\noindent \textbf{Contribution of the fragmentation term.}
On TSB-AD, the fragmentation term adds $+0.019$ (U) and $+0.012$ (M) F per pair over the posterior mass alone, and selecting the refinement strength (Eq.~\ref{eq:gate}) adds a further $+0.005$ and $+0.003$ ($p < 10^{-4}$; rows D and E of Table~\ref{tb:thresh_baselines}). Two controls, run on all three seeds at $a = 1$, show that this gain comes from each series' own temporal structure. The best constant cap on the posterior mass, even when tuned on the test series ($c \approx 0.12$), stays $0.014$--$0.015$ (U) and $0.006$--$0.009$ (M) F below \model. 


\noindent \textbf{From rate estimation to decision quality.}
Because F-score evaluates the resulting decisions, we assess $\hat\pi$ against the rate $r_{\text{opt}}$ that maximizes F-score. The estimated and optimal rates are positively correlated, with $\rho = 0.16$ on TSB-AD-U and $\rho = 0.24$ on TSB-AD-M. F-score varies little near its maximum, so a range of rates can yield near-optimal decisions. Using $\hat\pi$ achieves at least $90\%$ of the maximum per-series F-score for $29\%$ of pairs on TSB-AD-U and $30\%$ on TSB-AD-M. These proportions approach the $32\%$ achieved using the true anomaly ratio $\pi^*$ and exceed those achieved by the Top-10\% rule ($19\%$ and $21\%$, respectively).

\begin{figure*}[!t]
  \centering
  \includegraphics[width=\textwidth]{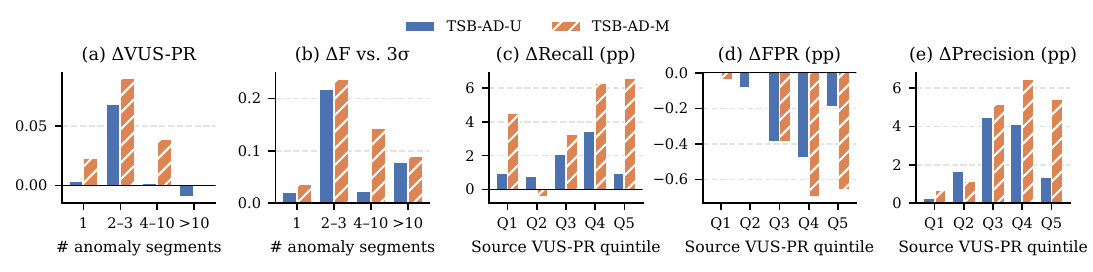}
  \vspace{-0.8cm}
  \caption{Where refinement helps. (a,~b) By the number of contiguous anomaly segments: paired change in VUS-PR from source to \model, and F of \model\ minus $3\sigma$ on the source score, both at full refinement ($a = 1$). (c--e) By quintile of source VUS-PR: change in recall, false-positive rate, and precision (percentage points) when the fully refined score replaces the source score at the same rate $\hat\pi$ (rows D and B of Table~\ref{tb:thresh_baselines}).}
  \vspace{-0.4cm}
  \label{fig:when_works}
\end{figure*}

\subsection{Refinement and Thresholding Are Complementary (RQ4)}
\label{ssec:when}

\noindent \textbf{Score $\times$ threshold decomposition.}
Rows A--E of Table~\ref{tb:thresh_baselines} separate the two contributions. Refinement improves F under every rule: with $\hat\pi$, from $0.176$ to $0.198$ (U) and from $0.187$ to $0.218$ (M) (rows B and D; $p = 1.6\times10^{-4}$ and $0.043$), and with Top-10\%, from $0.150$ to $0.166$ and from $0.177$ to $0.201$. Of the total gain from source $+$ $3\sigma$ (row~A) to full refinement with $\hat\pi$ (row~D), about three quarters comes from the threshold ($73\%$ U / $74\%$ M), $18\%$ / $22\%$ from refinement, and the rest from their interaction. Refinement also does not add false positives: under each rule, the refined score has the same or a lower FPR than the source (rows A vs.\ C and B vs.\ D, e.g., $0.177 \to 0.095$ with $\hat\pi$ on M). A practical consequence is that Eq.~\ref{eq:pihat} applied directly to the source score (row~B) already delivers most of the F gain as a lightweight, standalone threshold, while the full loop additionally improves ranking quality (Table~\ref{tb:performance_overview_main}).

\noindent \textbf{Gains by anomaly structure.}
Figure~\ref{fig:when_works}(a,~b) groups time series by the number of contiguous anomaly segments. Refinement yields the largest gains for series with few anomaly segments, with gains diminishing beyond $10$ segments and turning slightly negative on TSB-AD-U. For time series with $2$--$3$ segments, refinement improves VUS-PR over the source scores by $0.068$ on TSB-AD-U and $0.089$ on TSB-AD-M. The corresponding F-score gains over applying the $3\sigma$ rule to the source scores are $0.22$ and $0.24$, respectively. 
Beyond $10$ segments, the VUS-PR change is close to zero ($-0.010$ on TSB-AD-U and $+0.001$ on TSB-AD-M). These series already have the strongest source scores of all groups (mean source VUS-PR $0.41$ and $0.31$), leaving little room for refinement, and \model\ largely preserves them. Their frequent anomalies also give the score distribution a well-populated tail, from which $\hat\pi$ is estimated most accurately (mean error $0.037$ on both benchmarks, the lowest of all groups). As a result, the decision still improves substantially, with F-score gains of $0.078$ and $0.089$ over $3\sigma$.

\noindent \textbf{Refinement sharpens rather than amplifies.}
Fig.~\ref{fig:when_works}(c--e) compares the refined and source scores at the same rate $\hat\pi$, hence the same number of flagged points, by quintile of source VUS-PR. Overall, refinement raises recall by $1.6$ (U) and $4.0$ (M) percentage points, lowers the FPR by $0.23$ and $0.36$ points, and raises precision by $2.4$ and $3.8$ points. The gains are largest for stronger sources (Q3--Q4 on TSB-AD-U and Q3--Q5 on TSB-AD-M), and on the weakest quintile, where the source carries almost no signal, and the FPR is left nearly unchanged.

\subsection{Ablation and Sensitivity (RQ5)}
\label{ssec:ablation}

\noindent \textbf{Key design choices.}
We ablate the five design choices of the feedback loop on five representative detectors that span proximity (LOF), clustering (KMeansAD), forecasting (PatchTST, TimesNet), and reconstruction (TranAD) on TSB-AD-M. Each variant removes or replaces one component and keeps everything else fixed. All variants use full refinement ($a = 1$), so that Eq.~\ref{eq:gate} cannot fall back to the source score and mask a weaker loop, and all F values use the threshold of Eq.~\ref{eq:pihat}. In Table~\ref{tab:ablation}, every variant is below the full \model\ ($0.290$ VUS-PR / $0.217$ F) on both averages.

\begin{table*}[!t]
\centering
\footnotesize
\renewcommand{\arraystretch}{0.9}
\setlength{\aboverulesep}{0.25ex}
\setlength{\belowrulesep}{0.35ex}
\caption{Ablation on TSB-AD-M at full refinement ($a = 1$). F uses Eq.~\ref{eq:pihat}, except for Source ($3\sigma$).}
\label{tab:ablation}
\resizebox{\textwidth}{!}{%
\begin{tabular}{l|cc|cc|cc|cc|cc|cc}
\toprule
& \multicolumn{2}{c|}{LOF}
& \multicolumn{2}{c|}{KMeansAD}
& \multicolumn{2}{c|}{PatchTST}
& \multicolumn{2}{c|}{TimesNet}
& \multicolumn{2}{c|}{TranAD}
& \multicolumn{2}{c}{\textbf{Average}} \\
\cmidrule(lr){2-3} \cmidrule(lr){4-5} \cmidrule(lr){6-7} \cmidrule(lr){8-9} \cmidrule(lr){10-11} \cmidrule(lr){12-13}
& VUS-PR & F & VUS-PR & F & VUS-PR & F & VUS-PR & F & VUS-PR & F & VUS-PR & F \\
\midrule
Source     & 0.146 & 0.052 & 0.303 & 0.131 & 0.252 & 0.046 & 0.191 & 0.046 & 0.295 & 0.119 & 0.237 & 0.079 \\
\midrule
NoBoost    & 0.146 & 0.068 & 0.303 & 0.213 & 0.252 & 0.181 & 0.191 & 0.103 & 0.295 & 0.219 & 0.237 & 0.157 \\
NoPG       & 0.214 & 0.159 & 0.341 & 0.250 & 0.286 & 0.219 & 0.245 & 0.201 & 0.290 & 0.215 & 0.275 & 0.209 \\
DPGMM      & 0.211 & 0.040 & 0.328 & 0.162 & 0.297 & 0.029 & 0.232 & 0.025 & 0.298 & 0.068 & 0.273 & 0.065 \\
NoVar      & 0.255 & 0.200 & 0.299 & 0.204 & 0.288 & 0.203 & 0.251 & 0.204 & 0.286 & 0.210 & 0.276 & 0.204 \\
FitTeacher & 0.203 & 0.155 & 0.226 & 0.162 & 0.271 & 0.210 & 0.269 & 0.229 & 0.246 & 0.181 & 0.243 & 0.187 \\
\midrule
\model     & 0.264 & 0.208 & 0.339 & 0.247 & 0.293 & 0.210 & 0.257 & 0.200 & 0.295 & 0.220 & \textbf{0.290} & \textbf{0.217} \\
\bottomrule
\end{tabular}
}
\end{table*}

\noindent \textbf{NoBoost: is iterative refinement needed?} This variant fits the GMM once on the source score and thresholds it with Eq.~\ref{eq:pihat}, without any boosting round. Scores are unchanged (VUS-PR $0.237$), yet F doubles from $0.079$ (source, $3\sigma$) to $0.157$. The posterior-derived threshold alone therefore supplies over half of the F gain, while boosting supplies the remaining $+0.060$ F and all of the $+0.053$ VUS-PR. Therefore, the threshold and the refinement loop are complementary. On a source that already ranks anomalies well, such as TranAD, thresholding is enough. On weak sources, such as LOF ($0.068$ vs.\ $0.208$) and TimesNet ($0.103$ vs.\ $0.200$), the ranking must first be repaired by refinement before any threshold can succeed.

\noindent \textbf{NoPG: why gate the variance by the posterior?} This variant uses the raw variance $\mathbf{v}$ instead of $\bar{\mathbf{q}}\odot\mathbf{v}$ in Eq.~\ref{eq:calibrated}. Averages drop to $0.275$ / $0.209$, and the loss is concentrated where normal regions are noisy: on LOF, VUS-PR falls from $0.264$ to $0.214$ and F from $0.208$ to $0.159$. On TranAD, ungated refinement even ends below the source score. Prediction variance is inflated by weak-learner noise on normal points as much as by genuine disagreement on anomalies. Without the gate, that noise is fed back as anomaly evidence, whereas the posterior restricts the variance to where it is informative.

\noindent \textbf{NoVar: why is the posterior alone not enough?} This variant builds the pseudo-target from the posterior only, without the variance term. It drops to $0.276$ / $0.204$, comparable to NoPG, and on KMeansAD ends below the source ($0.299$ vs.\ $0.303$). Because the posterior is derived from the current score, regressing on it alone largely reinforces the mixture model's interpretation of that score. The variance adds information about disagreement among successive weak learners. The posterior identifies \emph{where} this disagreement is informative, and the variance determines \emph{how much} to adjust the score.

\noindent \textbf{DPGMM: why exactly two mixture components?} Replacing the two-component GMM with a Dirichlet process GMM allows the number of components to adapt to the data. Mean VUS-PR changes little ($0.273$), with small gains for PatchTST and TranAD and a decline from $0.264$ to $0.211$ for LOF. The effect is greater on thresholding: F-score falls to $0.065$, below the $0.079$ achieved by applying $3\sigma$ to the source scores. The additional components split the upper tail of the score distribution. Across LOF, PatchTST, and TimesNet, the highest-mean component contains a median of $0.09\%$ of points and accounts for less than $1\%$ of points on $83\%$ of time series. Estimating anomaly prevalence from this component alone pushes $\hat\pi_{\text{mass}}$ toward its lower bound, leaving anomalies undetected. The two-component GMM assigns a single component to the anomalous class, preserving the interpretation of its posterior mass that both gating and thresholding rely on (Section~\ref{ssec:posterior}).

\begin{figure}[!t]
  \centering
  \includegraphics[width=\linewidth]{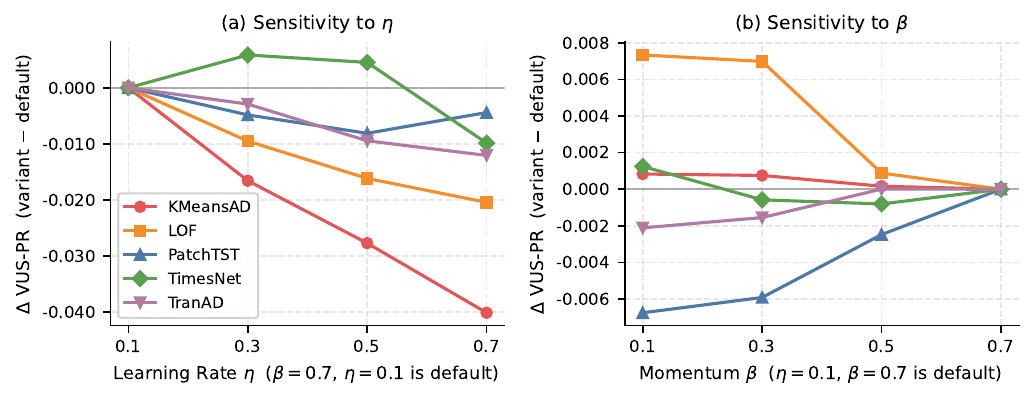}
  \vspace{-0.7cm}
  \caption{Sensitivity to the (a) learning rate $\eta$ and (b) EMA momentum $\beta$.}
  \vspace{-0.3cm}
  \label{fig:hp_sensitivity}
\end{figure}

\noindent \textbf{FitTeacher: why fit residuals?} FitTeacher follows UADB by training each weak learner to fit the full pseudo-target $\hat{\mathbf{y}}^{(t)}$. In \model, each learner fits the residual $\hat{\mathbf{y}}^{(t)} - \mathbf{f}^{(t)}$. FitTeacher produces the largest decline in mean VUS-PR among the ablations. The decline is particularly pronounced for detectors with strong source scores: VUS-PR falls from $0.303$ to $0.226$ for KMeansAD and from $0.295$ to $0.246$ for TranAD. TimesNet, whose source scores are weaker, is the only detector that benefits from the more aggressive update.
Fitting the full pseudo-target requires each learner to reconstruct the entire score profile, which can overwrite source scores that are already accurate. Fitting the residual directs the update toward discrepancies between the current scores and the pseudo-target, limiting corrections where they already agree (Section~\ref{ssec:boosting}). This mechanism also helps explain the declines observed for UADB on detectors with strong source scores.

Overall, each component addresses a distinct failure mode. Without boosting, weak sources stay weak; without gating, noise is amplified; without variance, the loop has no new evidence; with a flexible mixture, the threshold collapses; and with direct regression, good sources are over-corrected. Among the evaluated configurations, only the full combination is consistently strong in both score quality and detection.

\noindent \textbf{Hyperparameter sensitivity.}
We sweep the learning rate $\eta$ and the EMA momentum $\beta$ over $\{0.1, 0.3, 0.5, 0.7\}$, one at a time with the other at its default, on the same five detectors and the $180$ TSB-AD-M time series in Table~\ref{tb:hyperparams}.
Large learning rates hurt (Fig.~\ref{fig:hp_sensitivity}(a)): at $\eta = 0.7$, all five detectors lose VUS-PR, from $0.004$ (PatchTST) to $0.040$ (KMeansAD), as large steps overshoot the calibrated pseudo-target (Section~\ref{ssec:boosting}). \model\ is robust to $\beta$ (Fig.~\ref{fig:hp_sensitivity}(b)): the worst case is $-0.007$ (PatchTST, $\beta = 0.1$), and for $\beta \in [0.5, 0.7]$ every detector stays within $0.003$ of the default. A small learning rate with moderate posterior smoothing is thus a robust choice that needs no aggressive tuning.

\begin{figure}[!t]
\centering
\includegraphics[width=\linewidth]{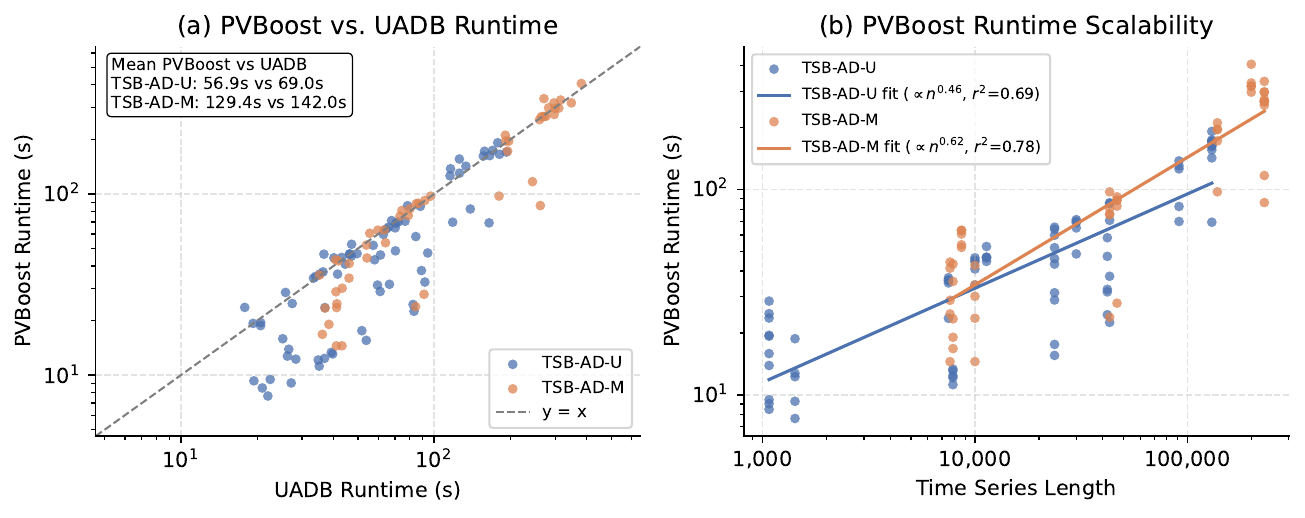}
\vspace{-0.7cm}
\caption{Runtime of \model\ and UADB, run back-to-back on identical hardware. (a) Per-series runtime of \model\ versus UADB; the dashed line denotes $y=x$. (b) \model\ runtime as a function of time-series length, with a power-law fit for TSB-AD-U and TSB-AD-M separately.}
\vspace{-0.5cm}
\label{fig:runtime}
\end{figure}

\subsection{Runtime Analysis (RQ6)}
\label{ssec:runtime}

\begin{figure*}[!t]
 \centering
 \includegraphics[width=\linewidth]{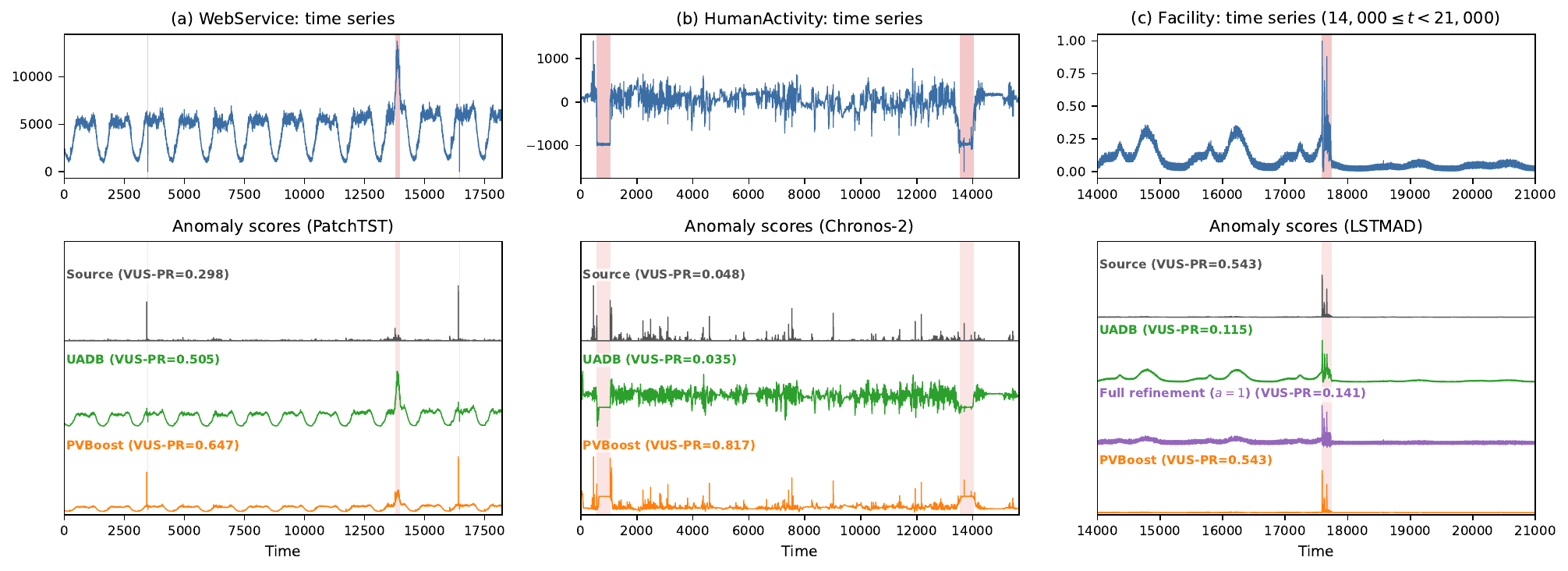}
 \vspace{-0.8cm}
 \caption{Case studies of the default \model\ (Eq.~\ref{eq:gate}). Top: time series, with ground-truth anomalies shaded red. Bottom: min--max-scaled anomaly scores, one lane per method. In (c), the purple lane is the fully refined score that Eq.~\ref{eq:gate} rejects.}
 \vspace{-0.5cm}
 \label{fig:case_study}
\end{figure*}

\noindent \textbf{Runtime versus UADB.}
We compare \model\ with UADB, the closest boosting baseline, across the full range of time series lengths in TSB-AD-U and TSB-AD-M. \model\ reduces mean runtime per series from $69.0$ to $56.9$\,s on TSB-AD-U and from $142.0$ to $129.4$\,s on TSB-AD-M (Fig.~\ref{fig:runtime}(a), paired Wilcoxon $p=1.5\times10^{-5}$ and $0.013$, respectively). \model\ is faster on average for every detector, with the largest gap on short series (median $13.9$ vs.\ $27.2$\,s on TSB-AD-U). Early stopping based on posterior drift (Section~\ref{ssec:boosting}) lets \model\ stop early on average $7.9$ rounds, whereas UADB runs all $10$ rounds because it lacks a label-free convergence criterion. Warm-started EM keeps per-round costs comparable despite the additional GMM fit, with a median runtime ratio of $1.01$ when \model\ completes all $T=10$ rounds. 

\noindent \textbf{Scalability with series length.}
Runtime grows sub-linearly with length over $10^3$ to $2.3\times10^5$ time steps (Fig.~\ref{fig:runtime}(b)): power-law exponents are $0.46$ on TSB-AD-U ($r^2 = 0.69$) and $0.62$ on TSB-AD-M ($r^2 = 0.78$), so a $100\times$ longer series takes $8$--$17\times$ longer. Weak-learner training uses a fixed sample budget per epoch (Section~\ref{ssec:implementation}), so only prediction, GMM fitting, and thresholding, each linear in $n$, grow with length.

\subsection{Case Study}
\label{ssec:case_study}

Fig.~\ref{fig:case_study} illustrates three behaviors of the default \model. (a) On WebService, PatchTST's noisy scores poorly separate normal and anomalous regions. UADB amplifies the central anomaly and misses both flanking anomalies. \model\ strengthens all three and suppresses scores in normal regions (VUS-PR $0.298 \to 0.647$). (b) On HumanActivity, Chronos-2's forecast errors respond weakly to two sustained level shifts (VUS-PR $0.048$, UADB $0.035$). \model\ separates both shifts from the normal regime ($0.817$). The fragmentation test caps the posterior mass estimate at $0.065$ (uncapped $0.138$), close to $\pi^* = 6.2\%$. Decision coherence improves with $a$ ($C/E_0$ decreases from $0.60$ at $a = 0$ to $0.03$ at $a = 1$), so Eq.~\ref{eq:gate} selects full refinement. F-score rises from $0.007$ ($3\sigma$) to $0.889$. (c) On Facility, LSTMAD already isolates the single anomaly ($0.543$). Full refinement amplifies normal periodic fluctuations, reducing VUS-PR to $0.141$ (UADB $0.115$). The source decisions are most coherent ($C/E_0 = 0.38$ at $a = 0$ vs.\ $0.56$ at $a = 1$), so Eq.~\ref{eq:gate} retains the source scores ($a^* = 0$). By refining weak scores and retaining strong ones in these cases, \model\ illustrates how adaptive refinement contributes to greater stability than UADB.

\section{Limitations}
\label{sec:limitations}

\noindent \textbf{Bimodal score assumption.}
The two-component mixture assumes that the score distribution separates into a normal majority and an anomalous minority, a deliberate design choice (Sections~\ref{ssec:posterior} and~\ref{ssec:ablation}). However, scores from detectors with multi-modal failure modes, or from heavily contaminated data where the normal mode itself is fragmented, may nonetheless violate it. Structured mixture families that preserve a well-defined anomaly component while admitting richer normal structure are a promising direction.

\noindent \textbf{Rare and fragmented anomalies.}
The anomaly rate used for thresholding inherits the posterior mass cap of $0.15$. At $\pi^* < 1\%$, \model\ achieves higher recall than the $3\sigma$ rule at the cost of more false positives (Fig.~\ref{fig:pihat_bucket}). For highly fragmented anomalies, refinement largely preserves the already strong source scores, and thresholding drives the detection gains (Fig.~\ref{fig:when_works}(a,~b)). These findings motivate future work on reliable rate estimation at anomaly rates well below $1\%$ and fragmentation tests tailored to temporally dispersed anomalies.

\noindent \textbf{Offline batch setting.}
The loop runs offline over the full time series: each iteration refits the GMM on all scores and trains a weak learner on the whole sequence. Streaming applications would require online posterior updates, sliding-window variance estimation, and incremental weak-learner training, and how the feedback loop behaves under concept drift remains open.

\section{Conclusion}
\label{sec:conclusion}

We revisited the \emph{last mile} of unsupervised TSAD: jointly refining black-box detector scores and deriving reliable thresholds, addressing three challenges previously treated separately. Our model-agnostic framework, \model, couples both tasks through a self-reinforcing posterior--variance loop: mixture-model posteriors gate prediction variance into calibrated refinement signals, while the same posterior proposes the anomaly rate that, capped by a temporal-coherence test, sets the threshold; the same test decides per time series how much of the refinement to keep. Across nine time series domains on TSB-AD benchmark and $16$ base detectors, \model\ improves score quality across detector categories and substantially outperforms common thresholding methods, with ablations supporting each component's contribution. These findings motivate explicit modeling of the often-overlooked thresholding stage over ad hoc heuristics. Future work will target reliable rate estimation for very rare anomalies and extend \model\ to richer mixture families and streaming settings.

\section*{AI USE STATEMENT}
We limited our use of generative AI tools to manuscript editing and figure design. These tools assisted with language polishing, grammar correction, and the development of color palettes. We reviewed all AI-assisted text and visual elements for accuracy and consistency with the intended meaning. We take full responsibility for the final content of this work, including all text, figures, claims, and artifacts.

\bibliographystyle{IEEEtran}
\bibliography{ref}

@String{Computing = "Computing" }

@String{Springer = "Springer-Verlag" }

@article{schmidl2022anomaly,
  title={Anomaly detection in time series: a comprehensive evaluation},
  author={Schmidl, Sebastian and Wenig, Phillip and Papenbrock, Thorsten},
  journal={Proceedings of the VLDB Endowment},
  volume={15},
  number={9},
  pages={1779--1797},
  year={2022},
  publisher={VLDB Endowment}
}

@article{han2022adbench,
  title={Adbench: Anomaly detection benchmark},
  author={Han, Songqiao and Hu, Xiyang and Huang, Hailiang and Jiang, Minqi and Zhao, Yue},
  journal={Advances in Neural Information Processing Systems},
  volume={35},
  pages={32142--32159},
  year={2022}
}

@inproceedings{liu2008isolation,
  title={Isolation forest},
  author={Liu, Fei Tony and Ting, Kai Ming and Zhou, Zhi-Hua},
  booktitle={2008 eighth ieee international conference on data mining},
  pages={413--422},
  year={2008},
  organization={IEEE}
}

@article{cao2023autood,
  title={AutoOD: Automatic Outlier Detection},
  author={Cao, Lei and Yan, Yizhou and Wang, Yu and Madden, Samuel and Rundensteiner, Elke A},
  journal={Proceedings of the ACM on Management of Data},
  volume={1},
  number={1},
  pages={1--27},
  year={2023},
  publisher={ACM New York, NY, USA}
}

@inproceedings{ye2023uadb,
  title={Uadb: Unsupervised anomaly detection booster},
  author={Ye, Hangting and Liu, Zhining and Shen, Xinyi and Cao, Wei and Zheng, Shun and Gui, Xiaofan and Zhang, Huishuai and Chang, Yi and Bian, Jiang},
  booktitle={2023 IEEE 39th International Conference on Data Engineering (ICDE)},
  pages={2593--2606},
  year={2023},
  organization={IEEE}
}

@article{rayana2016less,
  title={Less is more: Building selective anomaly ensembles},
  author={Rayana, Shebuti and Akoglu, Leman},
  journal={Acm transactions on knowledge discovery from data (tkdd)},
  volume={10},
  number={4},
  pages={1--33},
  year={2016},
  publisher={ACM New York, NY, USA}
}

@article{aggarwal2015theoretical,
  title={Theoretical foundations and algorithms for outlier ensembles},
  author={Aggarwal, Charu C and Sathe, Saket},
  journal={Acm sigkdd explorations newsletter},
  volume={17},
  number={1},
  pages={24--47},
  year={2015},
  publisher={ACM New York, NY, USA}
}

@article{sylligardos2023choose,
  title={Choose wisely: An extensive evaluation of model selection for anomaly detection in time series},
  author={Sylligardos, Emmanouil and Boniol, Paul and Paparrizos, John and Trahanias, Panos and Palpanas, Themis},
  journal={Proceedings of the VLDB Endowment},
  volume={16},
  number={11},
  pages={3418--3432},
  year={2023},
  publisher={VLDB Endowment}
}

@inproceedings{breunig2000lof,
  title={LOF: identifying density-based local outliers},
  author={Breunig, Markus M and Kriegel, Hans-Peter and Ng, Raymond T and Sander, J{\"o}rg},
  booktitle={Proceedings of the 2000 ACM SIGMOD international conference on Management of data},
  pages={93--104},
  year={2000}
}

@article{boniol2021unsupervised,
  title={Unsupervised and scalable subsequence anomaly detection in large data series},
  author={Boniol, Paul and Linardi, Michele and Roncallo, Federico and Palpanas, Themis and Meftah, Mohammed and Remy, Emmanuel},
  journal={The VLDB Journal},
  pages={1--23},
  year={2021},
  publisher={Springer}
}

@book{aggarwal2017introduction,
  title={An introduction to outlier analysis},
  author={Aggarwal, Charu C and Aggarwal, Charu C},
  year={2017},
  publisher={Springer}
}

@inproceedings{sakurada2014anomaly,
  title={Anomaly detection using autoencoders with nonlinear dimensionality reduction},
  author={Sakurada, Mayu and Yairi, Takehisa},
  booktitle={Proceedings of the MLSDA 2014 2nd workshop on machine learning for sensory data analysis},
  pages={4--11},
  year={2014}
}

@article{munir2018deepant,
  title={DeepAnT: A deep learning approach for unsupervised anomaly detection in time series},
  author={Munir, Mohsin and Siddiqui, Shoaib Ahmed and Dengel, Andreas and Ahmed, Sheraz},
  journal={Ieee Access},
  volume={7},
  pages={1991--2005},
  year={2018},
  publisher={IEEE}
}

@misc{IOPS,
  title = {
   {\url{http://iops.ai/dataset_detail/?id=10}}
}}

@dataset{markus_thill_2020_3762385,
  author       = {Markus Thill and
                  Wolfgang Konen and
                  Thomas Bäck},
  title        = {{MarkusThill/MGAB: The Mackey-Glass Anomaly Benchmark},
  {\url{https://doi.org/10.5281/zenodo.3762385}}},
  month        = apr,
  year         = 2020,
  publisher    = {Zenodo},
  version      = {v1.0.1},
  doi          = {10.5281/zenodo.3762385}
  
}

@dataset{yahoo,
  author       = {N. Laptev and
                  S. Amizadeh and
                  Y. Billawala},
  title        = {{S5 - A Labeled Anomaly Detection Dataset, version 1.0(16M)}},
  month        = Mar,
  year         = 2015,
  publisher    = {},
  version      = {},
  doi          = {},
  url          = {https://webscope.sandbox.yahoo.com/catalog.php?datatype=s&did=70}
}

@article{tuli2022tranad,
  title={TranAD: deep transformer networks for anomaly detection in multivariate time series data},
  author={Tuli, Shreshth and Casale, Giuliano and Jennings, Nicholas R},
  journal={Proceedings of the VLDB Endowment},
  volume={15},
  number={6},
  pages={1201--1214},
  year={2022},
  publisher={VLDB Endowment}
}

@inproceedings{xu2021anomaly,
  title={Anomaly Transformer: Time Series Anomaly Detection with Association Discrepancy},
  author={Xu, Jiehui and Wu, Haixu and Wang, Jianmin and Long, Mingsheng},
  booktitle={International Conference on Learning Representations},
  year={2021}
}

@article{boniol2021sand,
  title={SAND: streaming subsequence anomaly detection},
  author={Boniol, Paul and Paparrizos, John and Palpanas, Themis and Franklin, Michael J},
  journal={Proceedings of the VLDB Endowment},
  volume={14},
  number={10},
  pages={1717--1729},
  year={2021},
  publisher={VLDB Endowment}
}

@inproceedings{ramaswamy2000efficient,
  title={Efficient algorithms for mining outliers from large data sets},
  author={Ramaswamy, Sridhar and Rastogi, Rajeev and Shim, Kyuseok},
  booktitle={Proceedings of the 2000 ACM SIGMOD international conference on Management of data},
  pages={427--438},
  year={2000}
}

@book{aggarwal_outlier_2017,
	edition = {2},
	title = {Outlier {Analysis}},
	isbn = {978-3-319-47577-6},
	url = {https://www.springer.com/gp/book/9783319475776},
	language = {en},
	urldate = {2021-08-27},
	publisher = {Springer International Publishing},
	author = {Aggarwal, Charu C.},
	year = {2017},
	doi = {10.1007/978-3-319-47578-3},
}

@inproceedings{malhotra_long_2015,
	title = {Long {Short} {Term} {Memory} {Networks} for {Anomaly} {Detection} in {Time} {Series}},
	booktitle = {{ESANN}},
	author = {Malhotra, Pankaj and Vig, L. and Shroff, Gautam M. and Agarwal, Puneet},
	year = {2015},
}

@inproceedings{scholkopf_support_1999,
	address = {Cambridge, MA, USA},
	series = {{NIPS}'99},
	title = {Support vector method for novelty detection},
	urldate = {2021-08-27},
	booktitle = {Proceedings of the 12th {International} {Conference} on {Neural} {Information} {Processing} {Systems}},
	publisher = {MIT Press},
	author = {Schölkopf, Bernhard and Williamson, Robert and Smola, Alex and Shawe-Taylor, John and Platt, John},
	month = nov,
	year = {1999},
	pages = {582--588},
}

@inproceedings{tatbul2018precision,
  title={Precision and recall for time series},
  author={Tatbul, Nesime and Lee, Tae Jun and Zdonik, Stan and Alam, Mejbah and Gottschlich, Justin},
  booktitle={Proceedings of the 32nd International Conference on Neural Information Processing Systems},
  pages={1924--1934},
  year={2018}
}

@inproceedings{lai2021revisiting,
  title={Revisiting Time Series Outlier Detection: Definitions and Benchmarks},
  author={Lai, Kwei-Herng and Zha, Daochen and Xu, Junjie and Zhao, Yue and Wang, Guanchu and Hu, Xia},
  booktitle={NeurIPS Track on Datasets and Benchmarks},
  year={2021}
}

@article{blazquez2021review,
  title={A Review on outlier/Anomaly Detection in Time Series Data},
  author={Bl{\'a}zquez-Garc{\'\i}a, Ane and Conde, Angel and Mori, Usue and Lozano, Jose A},
  journal={ACM Computing Surveys (CSUR)},
  volume={54},
  number={3},
  pages={1--33},
  year={2021},
  publisher={ACM New York, NY, USA}
}

@misc{filonov2016multivariate,
      title={Multivariate Industrial Time Series with Cyber-Attack Simulation: Fault Detection Using an LSTM-based Predictive Data Model}, 
      author={Pavel Filonov and Andrey Lavrentyev and Artem Vorontsov},
      year={2016},
      eprint={1612.06676},
      archivePrefix={arXiv},
      primaryClass={cs.LG}
}

@inproceedings{10.1145/3292500.3330672,
author = {Su, Ya and Zhao, Youjian and Niu, Chenhao and Liu, Rong and Sun, Wei and Pei, Dan},
title = {Robust Anomaly Detection for Multivariate Time Series through Stochastic Recurrent Neural Network},
year = {2019},
isbn = {9781450362016},
publisher = {Association for Computing Machinery},
address = {New York, NY, USA},
url = {https://doi.org/10.1145/3292500.3330672},
doi = {10.1145/3292500.3330672},
booktitle = {Proceedings of the 25th ACM SIGKDD International Conference on Knowledge Discovery and Data Mining},
pages = {2828–2837},
numpages = {10},
location = {Anchorage, AK, USA},
series = {KDD '19}
}

@phdthesis{greenwald_improved_1990,
	type = {Thesis},
	title = {Improved detection and classification of arrhythmias in noise-corrupted electrocardiograms using contextual information},
	copyright = {M.I.T. theses are protected by copyright. They may be viewed from this source for any purpose, but reproduction or distribution in any format is prohibited without written permission. See provided URL for inquiries about permission.},
	url = {https://dspace.mit.edu/handle/1721.1/29206},
	language = {eng},
	urldate = {2022-02-07},
	school = {Massachusetts Institute of Technology},
	author = {Greenwald, Scott David},
	year = {1990},
	note = {Accepted: 2005-10-07T20:45:22Z},
}

@article{goldstein2012histogram,
  title={Histogram-based outlier score (hbos): A fast unsupervised anomaly detection algorithm},
  author={Goldstein, Markus and Dengel, Andreas},
  journal={KI-2012: poster and demo track},
  volume={9},
  year={2012},
  publisher={Citeseer}
}

@inproceedings{wu2022timesnet,
  title={TimesNet: Temporal 2D-Variation Modeling for General Time Series Analysis},
  author={Wu, Haixu and Hu, Tengge and Liu, Yong and Zhou, Hang and Wang, Jianmin and Long, Mingsheng},
  booktitle={The Eleventh International Conference on Learning Representations},
  year={2022}
}

@article{ansari2025chronos2,
  title={Chronos-2: From Univariate to Universal Forecasting},
  author={Ansari, Abdul Fatir and Shchur, Oleksandr and K{\"u}ken, Jaris and Auer, Andreas and Han, Boran and Mercado, Pedro and Rangapuram, Syama Sundar and Shen, Huibin and Stella, Lorenzo and Zhang, Xiyuan and others},
  journal={arXiv preprint arXiv:2510.15821},
  year={2025}
}

@article{cohen2025toto,
  title={This Time is Different: An Observability Perspective on Time Series Foundation Models},
  author={Cohen, Ben and Khwaja, Emaad and Doubli, Youssef and Lemaachi, Salahidine and Lettieri, Chris and Masson, Charles and Miccinilli, Hugo and Ram{\'e}, Elise and Ren, Qiqi and Rostamizadeh, Afshin and others},
  journal={arXiv preprint arXiv:2505.14766},
  year={2025}
}

@article{zhang2022efficient,
  title={Efficient kpi anomaly detection through transfer learning for large-scale web services},
  author={Zhang, Shenglin and Zhong, Zhenyu and Li, Dongwen and Fan, Qiliang and Sun, Yongqian and Zhu, Man and Zhang, Yuzhi and Pei, Dan and Sun, Jiyan and Liu, Yinlong and others},
  journal={IEEE Journal on Selected Areas in Communications},
  volume={40},
  number={8},
  pages={2440--2455},
  year={2022},
  publisher={IEEE}
}

@article{schmidl2024autotsad,
  title={AutoTSAD: Unsupervised Holistic Anomaly Detection for Time Series Data},
  author={Schmidl, Sebastian and Naumann, Felix and Papenbrock, Thorsten},
  journal={Proceedings of the VLDB Endowment},
  volume={17},
  number={11},
  pages={2987--3002},
  year={2024},
  publisher={VLDB Endowment}
}

@article{liu2024elephant,
  title={The Elephant in the Room: Towards A Reliable Time-Series Anomaly Detection Benchmark},
  author={Liu, Qinghua and Paparrizos, John},
  journal={Advances in Neural Information Processing Systems},
  volume={37},
  pages={108231--108261},
  year={2024}
}

@inproceedings{yairi2001fault,
  title={Fault detection by mining association rules from house-keeping data},
  author={Yairi, Takehisa and Kato, Yoshikiyo and Hori, Koichi},
  booktitle={proceedings of the 6th International Symposium on Artificial Intelligence, Robotics and Automation in Space},
  volume={18},
  pages={21},
  year={2001},
  organization={Citeseer}
}

@article{boniol2024dive,
  title={Dive into time-series anomaly detection: A decade review},
  author={Boniol, Paul and Liu, Qinghua and Huang, Mingyi and Palpanas, Themis and Paparrizos, John},
  journal={arXiv preprint arXiv:2412.20512},
  year={2024}
}

@inproceedings{siffer2017anomaly,
  title={Anomaly detection in streams with extreme value theory},
  author={Siffer, Alban and Fouque, Pierre-Alain and Termier, Alexandre and Largouet, Christine},
  booktitle={Proceedings of the 23rd ACM SIGKDD international conference on knowledge discovery and data mining},
  pages={1067--1075},
  year={2017}
}

@inproceedings{huet2022local,
  title={Local evaluation of time series anomaly detection algorithms},
  author={Huet, Alexis and Navarro, Jose Manuel and Rossi, Dario},
  booktitle={Proceedings of the 28th ACM SIGKDD Conference on Knowledge Discovery and Data Mining},
  pages={635--645},
  year={2022}
}

@article{wu2021current,
  title={Current time series anomaly detection benchmarks are flawed and are creating the illusion of progress},
  author={Wu, Renjie and Keogh, Eamonn J},
  journal={IEEE transactions on knowledge and data engineering},
  volume={35},
  number={3},
  pages={2421--2429},
  year={2021},
  publisher={IEEE}
}

@article{ahmad2017unsupervised,
  title={Unsupervised real-time anomaly detection for streaming data},
  author={Ahmad, Subutai and Lavin, Alexander and Purdy, Scott and Agha, Zuha},
  journal={Neurocomputing},
  volume={262},
  pages={134--147},
  year={2017},
  publisher={Elsevier}
}

@article{goldberger2000physiobank,
  title={PhysioBank, PhysioToolkit, and PhysioNet: components of a new research resource for complex physiologic signals},
  author={Goldberger, Ary L and Amaral, Luis AN and Glass, Leon and Hausdorff, Jeffrey M and Ivanov, Plamen Ch and Mark, Roger G and Mietus, Joseph E and Moody, George B and Peng, Chung-Kang and Stanley, H Eugene},
  journal={circulation},
  volume={101},
  number={23},
  pages={e215--e220},
  year={2000},
  publisher={Am Heart Assoc}
}

@inproceedings{mathur2016swat,
  title={SWaT: A water treatment testbed for research and training on ICS security},
  author={Mathur, Aditya P and Tippenhauer, Nils Ole},
  booktitle={2016 international workshop on cyber-physical systems for smart water networks (CySWater)},
  pages={31--36},
  year={2016},
  organization={IEEE}
}

@article{bachlin2009wearable,
  title={Wearable assistant for Parkinson’s disease patients with the freezing of gait symptom},
  author={Bachlin, Marc and Plotnik, Meir and Roggen, Daniel and Maidan, Inbal and Hausdorff, Jeffrey M and Giladi, Nir and Troster, Gerhard},
  journal={IEEE Transactions on Information Technology in Biomedicine},
  volume={14},
  number={2},
  pages={436--446},
  year={2009},
  publisher={IEEE}
}

@inproceedings{roggen2010collecting,
  title={Collecting complex activity datasets in highly rich networked sensor environments},
  author={Roggen, Daniel and Calatroni, Alberto and Rossi, Mirco and Holleczek, Thomas and F{\"o}rster, Kilian and Tr{\"o}ster, Gerhard and Lukowicz, Paul and Bannach, David and Pirkl, Gerald and Ferscha, Alois and others},
  booktitle={2010 Seventh international conference on networked sensing systems (INSS)},
  pages={233--240},
  year={2010},
  organization={IEEE}
}

@inproceedings{hundman2018detecting,
  title={Detecting spacecraft anomalies using lstms and nonparametric dynamic thresholding},
  author={Hundman, Kyle and Constantinou, Valentino and Laporte, Christopher and Colwell, Ian and Soderstrom, Tom},
  booktitle={Proceedings of the 24th ACM SIGKDD international conference on knowledge discovery \& data mining},
  pages={387--395},
  year={2018}
}

@online{tao_dataset,
  title = {TAO. \url{https://www.pmel.noaa.gov/}},
  organization = {Pacific Marine Environmental Laboratory (PMEL)},
  url = {https://www.pmel.noaa.gov/},
}

@article{tran2016distance,
  title={Distance-based outlier detection in data streams},
  author={Tran, Luan and Fan, Liyue and Shahabi, Cyrus},
  journal={Proceedings of the VLDB Endowment},
  volume={9},
  number={12},
  pages={1089--1100},
  year={2016},
  publisher={VLDB Endowment}
}

@article{sharafaldin2018toward,
  title={Toward generating a new intrusion detection dataset and intrusion traffic characterization.},
  author={Sharafaldin, Iman and Lashkari, Arash Habibi and Ghorbani, Ali A and others},
  journal={ICISSp},
  volume={1},
  pages={108--116},
  year={2018}
}

@inproceedings{ahmed2017wadi,
  title={WADI: a water distribution testbed for research in the design of secure cyber physical systems},
  author={Ahmed, Chuadhry Mujeeb and Palleti, Venkata Reddy and Mathur, Aditya P},
  booktitle={Proceedings of the 3rd international workshop on cyber-physical systems for smart water networks},
  pages={25--28},
  year={2017}
}

@article{boniol2025vus,
  title={VUS: effective and efficient accuracy measures for time-series anomaly detection},
  author={Boniol, Paul and Krishna, Ashwin K and Bruel, Marine and Liu, Qinghua and Huang, Mingyi and Palpanas, Themis and Tsay, Ruey S and Elmore, Aaron and Franklin, Michael J and Paparrizos, John},
  journal={The VLDB Journal},
  volume={34},
  number={3},
  pages={32},
  year={2025},
  publisher={Springer}
}

@article{paparrizos2022volume,
  title={Volume under the surface: a new accuracy evaluation measure for time-series anomaly detection},
  author={Paparrizos, John and Boniol, Paul and Palpanas, Themis and Tsay, Ruey S and Elmore, Aaron and Franklin, Michael J},
  journal={Proceedings of the VLDB Endowment},
  volume={15},
  number={11},
  pages={2774--2787},
  year={2022},
  publisher={VLDB Endowment}
}

@article{tsb_autoad,
    author = {Liu, Qinghua and Lee, Seunghak and Paparrizos, John},
    title = {TSB-AutoAD: Towards Automated Solutions for Time-Series Anomaly Detection},
  journal={PVLDB},
  volume={18},
  number={11},
  pages={4364--4379},
  year={2025},
  publisher={VLDB Endowment}
}

@inproceedings{paparrizos2025advances,
  title={Advances in time-series anomaly detection: Algorithms, benchmarks, and evaluation measures},
  author={Paparrizos, John and Boniol, Paul and Liu, Qinghua and Palpanas, Themis},
  booktitle={Proceedings of the 31st ACM SIGKDD Conference on Knowledge Discovery and Data Mining V. 2},
  pages={6151--6161},
  year={2025}
}

@article{qiu2025tab,
  title={Tab: Unified benchmarking of time series anomaly detection methods},
  author={Qiu, Xiangfei and Li, Zhe and Qiu, Wanghui and Hu, Shiyan and Zhou, Lekui and Wu, Xingjian and Li, Zhengyu and Guo, Chenjuan and Zhou, Aoying and Sheng, Zhenli and others},
  journal={arXiv preprint arXiv:2506.18046},
  year={2025}
}

@book{barnett1994outliers,
  title={Outliers in statistical data},
  author={Barnett, Vic and Lewis, Toby and others},
  volume={3},
  number={1}
}

@article{zamanzadeh2024deep,
  title={Deep learning for time series anomaly detection: A survey},
  author={Zamanzadeh Darban, Zahra and Webb, Geoffrey I and Pan, Shirui and Aggarwal, Charu and Salehi, Mahsa},
  journal={ACM Computing Surveys},
  volume={57},
  number={1},
  pages={1--42},
  year={2024},
  publisher={ACM New York, NY}
}

@inproceedings{tifrea2022semi,
  title={Semi-supervised novelty detection using ensembles with regularized disagreement},
  author={Tifrea, Alexandru and Stavarache, Eric and Yang, Fanny},
  booktitle={Uncertainty in Artificial Intelligence},
  pages={1939--1948},
  year={2022},
  organization={PMLR}
}

@inproceedings{nie2022time,
  title={A Time Series is Worth 64 Words: Long-term Forecasting with Transformers},
  author={Nie, Yuqi and Nguyen, Nam H and Sinthong, Phanwadee and Kalagnanam, Jayant},
  booktitle={The Eleventh International Conference on Learning Representations},
  year={2022}
}

@inproceedings{davis2006relationship,
  title={The relationship between Precision-Recall and ROC curves},
  author={Davis, Jesse and Goadrich, Mark},
  booktitle={Proceedings of the 23rd international conference on Machine learning},
  pages={233--240},
  year={2006}
}

@article{si2024timeseriesbench,
  title={TimeSeriesBench: An Industrial-Grade Benchmark for Time Series Anomaly Detection Models},
  author={Si, Haotian and Pei, Changhua and Cui, Hang and Yang, Jingwen and Sun, Yongqian and Zhang, Shenglin and Li, Jingjing and Zhang, Haiming and Han, Jing and Pei, Dan and others},
  journal={arXiv preprint arXiv:2402.10802},
  year={2024}
}

@article{Jacob2021Exathlon,
  title={Exathlon: A Benchmark for Explainable Anomaly Detection over Time Series},
  author={Vincent Jacob and Fei Song and Arnaud Stiegler and Bijan Rad and Yanlei Diao and Nesime Tatbul},
  journal={Proceedings of the VLDB Endowment},
  volume={14},
  number={11},
  pages={2613--2626},
  year={2021}
}

@article{von2018anomaly,
  title={Anomaly detection and localization for cyber-physical production systems with self-organizing maps},
  author={von Birgelen, Alexander and Niggemann, Oliver},
  journal={IMPROVE-Innovative Modelling Approaches for Production Systems to Raise Validatable Efficiency: Intelligent Methods for the Factory of the Future},
  pages={55--71},
  year={2018},
  publisher={Springer Berlin Heidelberg}
}

@misc{fleith2023cats,
  author = {Philippe Fleith},
  title = {Controlled anomalies time series (CATS) dataset},
  year = {2023},
  publisher = {Solenix Engineering GmbH},
  month = {September},
  doi = {10.5281/zenodo.8338435},
  note = {Accessed: 2023-09-01}
}

@article{moritz2018gecco,
  title={GECCO Industrial Challenge 2018 Dataset: A water quality dataset for the ‘Internet of Things: Online Anomaly Detection for Drinking Water Quality’competition at the Genetic and Evolutionary Computation Conference 2018, Kyoto, Japan},
  author={Moritz, Steffen and Rehbach, Frederik and Chandrasekaran, Sowmya and Rebolledo, Margarita and Bartz-Beielstein, Thomas},
  journal={Kyoto, Japan},
  year={2018}
}

@article{liu2025easyad,
  title={Easyad: A demonstration of automated solutions for time-series anomaly detection},
  author={Liu, Qinghua and Lee, Seunghak and Paparrizos, John},
  journal={Proceedings of the VLDB Endowment},
  volume={18},
  number={12},
  pages={5431--5434},
  year={2025},
  publisher={VLDB Endowment}
}

@inproceedings{perini2023estimating,
  title     = {Estimating the Contamination Factor's Distribution in Unsupervised Anomaly Detection},
  author    = {Perini, Lorenzo and B{\"u}rkner, Paul-Christian and Klami, Arto},
  booktitle = {Proceedings of the 40th International Conference on Machine Learning (ICML)},
  series    = {Proceedings of Machine Learning Research},
  volume    = {202},
  year      = {2023}
}

@misc{pvboost,
  author       = {{TheDatumOrg}},
  title        = {PVBoost},
  year         = {2026},
  howpublished = {\url{https://github.com/thedatumorg/PVBoost}}
}

\end{document}